\pdfoutput=1
\PassOptionsToPackage{dvipsnames}{xcolor}
\documentclass{article}
\usepackage{iclr2026_conference,times}
\usepackage[utf8]{inputenc}
\usepackage[T1]{fontenc}
\usepackage{amsmath,amssymb,amsthm}
\usepackage{hyperref}
\usepackage{url}
\usepackage{graphicx}
\usepackage{booktabs}
\usepackage{tabularx}
\usepackage{xltabular}
\usepackage{array}
\usepackage{xcolor}
\usepackage{fvextra}
\usepackage{pifont}
\usepackage{enumitem}
\usepackage{tikz}
\usepackage{pgfplots}
\pgfplotsset{compat=1.17}
\usetikzlibrary{arrows.meta, positioning, fit, calc, backgrounds}

\theoremstyle{plain}
\newtheorem{theorem}{Theorem}[section]
\newtheorem{lemma}[theorem]{Lemma}
\newtheorem{proposition}[theorem]{Proposition}
\newtheorem{corollary}[theorem]{Corollary}
\theoremstyle{remark}
\newtheorem{remark}[theorem]{Remark}

\newcommand{\code}[1]{\texttt{#1}}
\newcommand{\pccmark}{\textcolor{OliveGreen}{\ding{51}}}

\setlist{itemsep=2pt, topsep=4pt}

\hypersetup{colorlinks=true, linkcolor=MidnightBlue, citecolor=MidnightBlue, urlcolor=MidnightBlue}

\title{Proof-Carrying Claims: Claim-Level Verification for LLM Data Statements}

\author{Aivin V. Solatorio, Rafael Macalaba \& Olivier Dupriez \\
Development Data Group \\
Office of the World Bank Group Chief Statistician \\
The World Bank \\
1818 H Street N.W., \\
Washington, 20433 \\
District of Columbia, USA \\
\texttt{\{asolatorio,rmacalaba,odupriez\}@worldbank.org}
}

\iclrfinalcopy
\begin{document}

\maketitle

\begin{abstract}
When a language model answers a question from official statistics, a wrong figure in the answer can mislead its reader. Proof-Carrying Numbers (PCN) addresses this by verifying each number shown against an authoritative record. However, a sentence can still give the wrong country or the wrong direction while every number in it is verified. In this paper, we propose Proof-Carrying Claims (PCC), which extends the guarantee from the number to the whole claim. In PCC, the model writes a claim frame, i.e., the shape of a sentence whose fact-bearing words are references to records or to declared relations over them, and a deterministic renderer writes those words. A frame is accepted when five mechanical checks pass, and a connector such as ``but'' is accepted only when the condition it asserts holds. Verification needs no model call and works on streamed answers. We prove that, under five explicit assumptions about a finite declared vocabulary, an accepted claim is faithful to the records it cites, asserts nothing else and leaves no field of those records unchecked, and we show that PCN is a special case. We implement PCC with adapters for two statistical sources and evaluate it on five research questions. Our relations express 90\% of the record-based statements in answers that models wrote without verification for held-out questions. Across 1,000 questions, four models write claims that are accepted on 87\% to 95\% of first attempts. On 315 false sentences whose numbers are all valid, PCC accepts none, whereas numeric verification accepts 79\%, model judges accept 2\% to 10\% and a plan-and-template baseline accepts 29\%. PCC does not stop a model from hallucinating, but it guarantees that no hallucinated statement about the records is displayed as verified. The guarantee does not extend to the choice of records or to text outside claims.
\end{abstract}

\section{Introduction}\label{sec:1}

When a language model answers a question from official statistics, a wrong figure in the answer can mislead its reader. The same risk arises wherever a model answers from structured records, and in health 84.7\% of clinicians surveyed by \citet{kim2025} considered model hallucinations capable of causing patient harm. Proof-Carrying Numbers (PCN) addressed this problem for numbers. PCN moves verification into the renderer, which marks a number as verified after checking it mechanically against a record from an authoritative source \citep{solatorio2025}.

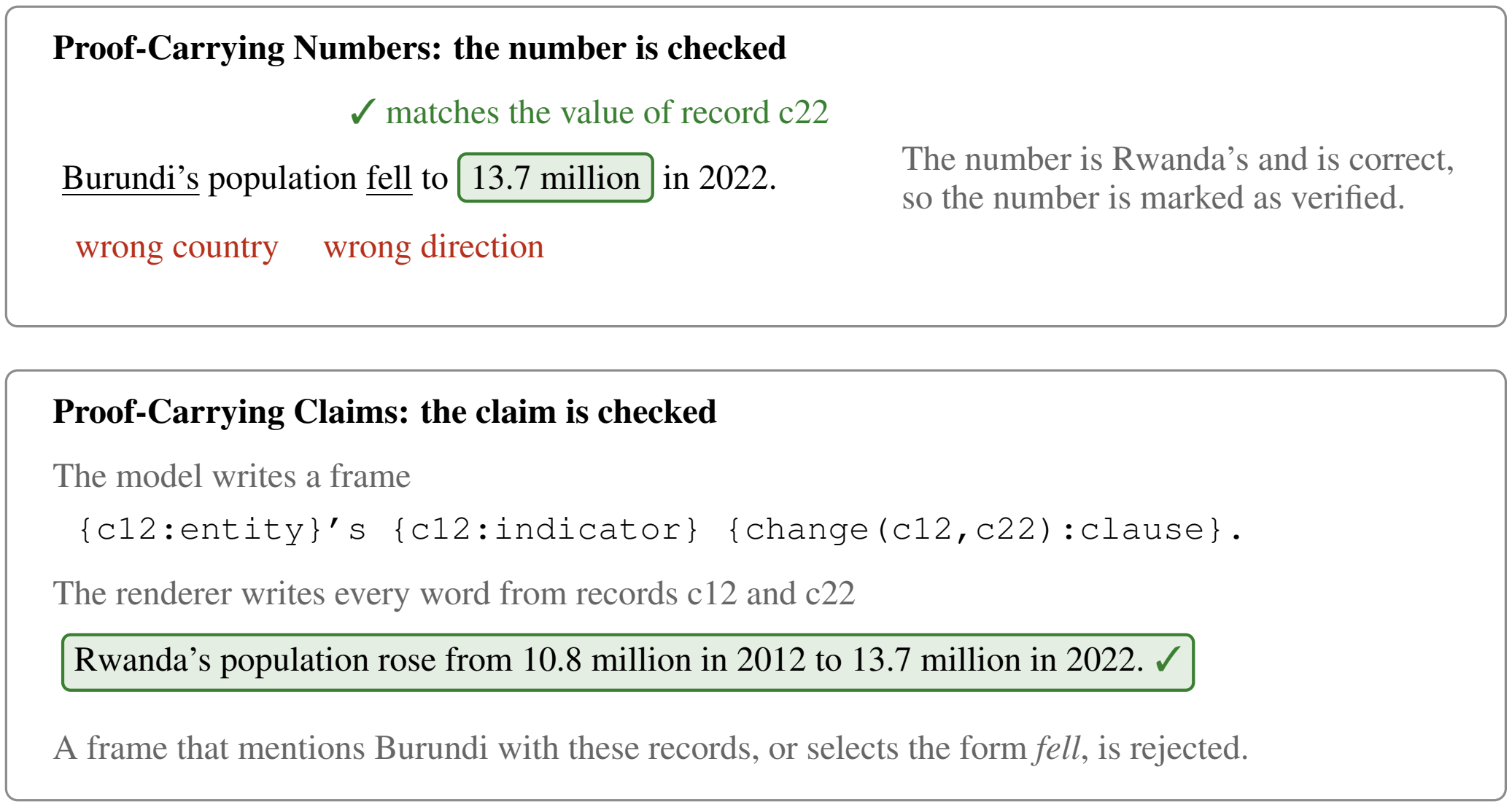
\begin{figure}[t]
\centering
\begin{tikzpicture}[font=\small, x=1cm, y=1cm,
  panel/.style={draw=black!45, rounded corners=3pt, line width=0.6pt},
  note/.style={font=\footnotesize, text=black!60},
  okbox/.style={draw=OliveGreen, fill=OliveGreen!10, rounded corners=2pt, line width=0.8pt, inner sep=3pt}]
\draw[panel] (0,0) rectangle (13.6,-2.9);
\node[anchor=west, font=\small\bfseries] at (0.3,-0.4) {Proof-Carrying Numbers: the number is checked};
\node[anchor=west, inner sep=0pt] (s) at (0.5,-1.55) {\underline{Burundi's} population \underline{fell} to \tikz[baseline=(n.base)]\node[okbox] (n) {13.7 million}; in 2022.};
\node[anchor=west, font=\footnotesize, text=OliveGreen] at (3.0,-0.95) {\ding{51} matches the value of record c22};
\node[anchor=west, font=\footnotesize, text=BrickRed] at (0.5,-2.2) {wrong country \quad wrong direction};
\node[anchor=west, note, align=left] at (8.0,-1.55) {The number is Rwanda's and is correct,\\so the number is marked as verified.};
\draw[panel] (0,-3.3) rectangle (13.6,-7.2);
\node[anchor=west, font=\small\bfseries] at (0.3,-3.7) {Proof-Carrying Claims: the claim is checked};
\node[anchor=west, note] at (0.3,-4.25) {The model writes a frame};
\node[anchor=west] at (0.5,-4.75) {\texttt{\{c12:entity\}'s \{c12:indicator\} \{change(c12,c22):clause\}.}};
\node[anchor=west, note] at (0.3,-5.35) {The renderer writes every word from records c12 and c22};
\node[anchor=west, okbox] at (0.5,-5.95) {Rwanda's population rose from 10.8 million in 2012 to 13.7 million in 2022. \textcolor{OliveGreen}{\ding{51}}};
\node[anchor=west, note] at (0.3,-6.75) {A frame that mentions Burundi with these records, or selects the form \emph{fell}, is rejected.};
\end{tikzpicture}
\caption{PCN verifies the number in a sentence that gives the wrong country and the wrong direction. Under PCC the model writes a frame and the renderer writes the sentence from the cited records, so the mark covers the whole claim.}\label{fig:1}
\end{figure}

However, the guarantee of PCN covers the number alone. Consider the World Development Indicators figures for Rwanda and Burundi, and the sentence ``Burundi's population fell to 13.7 million in 2022.'' The figure of 13.7 million is correct, but it is Rwanda's, and Rwanda's population rose. PCN marks the number as verified because it matches a record, even though the sentence gives the wrong country and the wrong direction. Figure~\ref{fig:1} shows this sentence under PCN and the corresponding claim under the protocol we propose.

This is what we call the \emph{verification gap at the claim level}. It takes the five forms of Table~\ref{tab:2}, and in all of them the numbers shown are real values from the data, so a check on numbers alone passes. Existing approaches address part of this gap (Section~\ref{sec:2}). Retrieval and citation show where a value came from, and symbolic references tie a value to a cell. However, in both cases the words around the value remain unchecked. Grounding a model in sources also does not by itself prevent errors. Legal research tools built on retrieval hallucinated on 17\% to 33\% of queries \citep{magesh2024}, and only 51.5\% of the sentences that generative search engines wrote were fully supported by their citations \citep{liu2023}. In medical answers, about 30\% of the statements of GPT-4 with retrieval were not supported by the sources it cited \citep{wu2024}. In our own evaluation, current models with the records in their context still wrote a wrong statement in 1.2\% to 15.6\% of their answers, depending on the model, as labelled by a model annotator (Section~\ref{sec:8.1}). Translation into logic and model judges assess the whole sentence, but only probabilistically.

In this paper, we propose \textbf{Proof-Carrying Claims (PCC)}, which extends verification from the number to the whole claim. Our key idea is that the model does not write facts. Instead, it writes the shape of a sentence and refers to facts through slots. Given these slots, a deterministic renderer fills them from the records, computes relational words such as ``rose'' or ``larger'', and adds any qualifier that a record requires, for example that a value is an estimate. As a result, a claim is marked when the model contributed no fact-bearing word and when the fields of the records behind it have all been shown, checked or carried forward.

In practice, text assembled from slots tends to repeat its subject from one sentence to the next, which makes an answer tiresome to read. Organizations that deploy such a system want verified answers, but if these answers read worse than answers that a model writes without verification, the cost to their users may lead them to reconsider. Models face a similar pressure and may move content out of claims into unmarked prose, where no guarantee applies. To address this, PCC offers several sentence shapes per relation, lets one subject run across several sentences, and accepts connectors such as ``but'' and ``then'' when the condition they assert holds. It also verifies a streamed answer claim by claim. Because this richer vocabulary must itself be trusted, we enumerate it mechanically and test our implementation by adversarial search with independent oracles.

Our contributions are as follows.

\begin{enumerate}
\item \textbf{Claim frames, field roles and a relation library.} The model emits the structure of a sentence and the renderer emits the fact-bearing words. We assign the fields of a source record roles with checks, and we design the sentence shapes of a relation to write the fields on which its arguments differ, which rules out cross-wiring by construction (Sections~\ref{sec:4.1} to \ref{sec:4.3}).
\item \textbf{Connected text under the same guarantee.} Statements can span several sentences with a carried subject, \emph{licensed connectors} are accepted when their condition holds, and direction and ordering words are decided on the values as displayed (Sections~\ref{sec:4.6} and \ref{sec:4.7}).
\item \textbf{Guarantees.} We prove soundness, coverage and completeness for an accepted claim under five explicit assumptions, and we show that PCN is the one-slot case (Section~\ref{sec:5}). We also describe a presentation layer that verifies a streamed answer and repairs a rejected claim while the answer continues (Section~\ref{sec:6}).
\item \textbf{An implementation and an evaluation.} We implement this protocol as a package with adapters for two statistical sources and evaluate it on five research questions (Sections~\ref{sec:7} and \ref{sec:8}).
\end{enumerate}

We implement PCC for the World Bank's Data360 API and Eurostat's SDMX interface. On 1,000 questions, four current models write frames that are accepted on 87\% to 95\% of first attempts and on at least 98.6\% after two retries. On 315 false sentences whose numbers all match records, PCC accepts none, whereas numeric verification accepts 79\%, model judges 2\% to 10\% and a plan-and-template baseline 29\%. The baseline's acceptances all fall in the four classes that depend on the status, breaks or sources of records or on connectors, which are the checks PCC adds to templates. Two rounds of adversarial search with independent oracles find no violation in the implementation we evaluate.

The protocol applies to any source that publishes records with declared dimensions and attributes. Statistical sources in SDMX are one such kind. Clinical observation records, which also have a subject, a time, a value with its unit and a status, are another. We evaluate PCC on two statistical sources. A simpler design would fill templates from the records, which already excludes a wrong name, period, value or direction. PCC additionally checks the status, breaks and comparability attributes of the records and the connectors between statements, and we compare the two designs empirically (Section~\ref{sec:8.5}). In this way, PCC addresses two limitations noted in the PCN paper, namely derived values and the correctness of the statement in which a number appears. It does not address whether the right records were chosen for the question, and we discuss this boundary in Section~\ref{sec:9}.

\section{Related Work}\label{sec:2}

\textbf{Mitigating hallucination.} Hallucination is widely regarded as a persistent property of language models \citep{ji2023,xu2024,kalai2025}. Retrieval-augmented generation supplies evidence at generation time \citep{lewis2020}, and citation and attribution methods expose where a statement came from \citep{zhang2025,schreieder2026}. However, none of these enforces that what is displayed agrees with what was retrieved. Fact-verification benchmarks such as FEVER \citep{thorne2018}, TabFact \citep{chen2020} and FEVEROUS \citep{aly2021}, and model-based scorers such as FActScore \citep{min2023} and SelfCheckGPT \citep{manakul2023}, classify or score a claim after it is written. They inherit the uncertainty of the models that implement them, so they estimate whether a statement is supported and cannot certify it.

\textbf{Proof-Carrying Numbers.} Under PCN \citep{solatorio2025} the model emits numbers as tokens bound to their source records, and the renderer draws a mark when the number matches the value of that record under a declared policy. PCN establishes soundness, fail-closed behavior and robustness to spoofing for numeric spans.

\textbf{References and formal translation.} SymGen prompts a model to interleave text with references to fields of the data \citep{hennigen2023}. However, the text between the references is unconstrained, and the authors note that a correct reference can sit inside an incorrect statement. PCC uses the same reference mechanism, and adds a closed lexicon for the words between references, a declared library of computations with preconditions, an account of the fields that were not referenced, and a proved guarantee. Logic-LM \citep{pan2023} and LINC \citep{olausson2023} translate a problem into a formal language and delegate inference to a solver. This makes the inference faithful, but a model still performs the translation and can add, drop or strengthen a premise. In PCC, by contrast, the model emits structure from the start, so no formalization of free text has to be trusted.

\textbf{Data-to-text generation.} In a template system a developer writes the rules that select and order the content, and the output is faithful when the rules are correct. However, such a system covers only the questions that the rules anticipate \citep{reiter1997,gatt2018}. Neural generators write fluent text but make more errors of content. In one study of open models on fresh structured data, most outputs contained at least one semantic error \citep{kasner2024}. Work that separates the plan of a text from its realization \citep{moryossef2019,puduppully2021,kale2020}, or that generates from logical forms over a table \citep{chenw2020,chenz2020}, improves faithfulness, but a neural model still writes the final text.

\textbf{Language models with deterministic renderers.} Three designs pair a language model with a renderer that writes the facts. In the first design, a model writes the rules of a data-to-text system as code in advance, and no model runs when text is produced \citep{warczynski2024,lango2025}. In the second, TempLM extracts templates from the outputs of a fine-tuned model, and at inference time the model selects the template and the field values \citep{zhang2023}. This is the design closest to PCC. However, its templates describe a single record in a fixed domain, and no step checks that the fixed words of a template hold for the values that fill it. In the third, built for statistical data, the model writes a query and the figures come from the published source, while the sentence around them remains the model's text \citep{radhakrishnan2024,tebrake2026}. A related approach checks model-written statements with programs that a model also writes \citep{eida2026}.

Unlike these designs, PCC uses the model as a planner at answer time, for open questions over the records retrieved for a question, and it treats the planner as untrusted. In our design, a word that expresses a direction, a comparison or a ranking is computed from the cited records, and preconditions on status and comparability decide whether the statement may be made. To our knowledge, no prior system combines a language-model planner with a renderer whose relational words are verified against the records.

\textbf{Other related areas.} PCC takes from the SDMX information model the separation of the dimensions that identify an observation from the attributes that qualify it \citep{sdmx2021,sdmxstatistica2025}, and enforces that separation where a model writes a sentence. Grammar-constrained decoding \citep{geng2023,willard2023} is complementary, since it prevents malformed frames for models whose decoder can be constrained, such as models run locally. Because a proof about a protocol does not establish that an implementation follows it, we test the verifier as parsers and compilers are tested, by random and differential testing and fuzzing \citep{claessen2000,mckeeman1998,manes2021}, with oracles that share no code with it \citep{barr2015}.

\section{Problem Formalization}\label{sec:3}

\subsection{Setting and record model}\label{sec:3.1}

We keep the setting of PCN. In this setting, a user issues a query $q$, and a retriever resolves it to a set of records $C$ from authoritative data. Given $C$, a model writes an output $y$ that mixes prose with \emph{data statements}, i.e., spans that assert something about the records in $C$. What may be said, and in what words, is governed by a policy $\Pi$. The \emph{operator}, i.e., the organization that deploys the system, declares this policy before generation. For example, the operator may be a statistical office that answers questions from its own data.

\textbf{Terminology.} We use \emph{record} for one published observation, and $C$ for the record set retrieved for the query. While PCN calls a record a claim, we reserve that word for the output of the model. In our usage, a \emph{claim} is the text between a pair of claim tags, also called a claim span. Each claim contains one \emph{statement}, which consists of one or more \emph{frames}, and a frame is the shape of one sentence. Inside a frame, a \emph{slot} is a reference either to fields of a record or to an output of a relation. Finally, the \emph{mark} is the symbol \pccmark{} that the presentation layer attaches to the rendering of an accepted statement.

We write a record as
\[c = \langle \mathrm{id},\ \mathrm{dims},\ v^{*},\ u,\ \mu \rangle\]
where dims is a finite map from dimension names to codes, $v^{*}$ is the reference value, $u$ is the unit and $\mu$ is a finite map of attributes. Indicator, entity and time are three keys of dims, and statistical sources add others, for example sex, age group, area, frequency and database. We call a dimension such as sex, age group or area a \emph{breakdown}, and we say that two records \emph{agree} on a dimension when they have the same code for it. If the policy declares that a code means ``total'' or ``not applicable'', we call it a \emph{default}. We also define a \emph{series} as the set of records that agree on all dimensions except time.

In addition, the policy assigns exactly one \textbf{role} to each field of a source record:
\[\mathrm{role}_\Pi : \mathrm{Fields} \to \{\textsf{identity},\ \textsf{measure},\ \textsf{comparability},\ \textsf{status},\ \textsf{annotation}\}\]
We say that a record is \emph{classified} when $\mathrm{role}_\Pi$ is defined on all of its non-null fields.

\subsection{The content of a data statement}\label{sec:3.2}

To define the correctness of a statement, we break its content into atomic assertions. For example, consider the sentence ``Rwanda's population rose from 10.8 million in 2012 to 13.7 million in 2022.'' This sentence makes several assertions, each of which can be true or false on its own, and we distinguish four kinds.

\begin{itemize}
\item \textbf{Binding assertions.} A binding assertion says that a field of a record has a certain value: dimension or value $f$ of record $c$ is $x$. In the example, ``Rwanda'', ``population'', ``2022'' and ``13.7 million'' make four binding assertions about one record.
\item \textbf{Relational assertions.} A relational assertion says something about several records together: output $g$ of relation $\rho$ over records $c_1, \ldots, c_k$ is $z$. In the example, ``rose'' asserts that the 2022 value is higher than the 2012 value. Phrases such as ``larger than'' and ``by 26\%'' are also relational assertions.
\item \textbf{Discourse assertions.} A connective between two statements asserts a relation between them: ``but'' asserts a contrast, ``then'' a succession and ``because'' a cause.
\item \textbf{Implicit assertions.} A statement also makes assertions that are not written in it. One that shows a value without qualification asserts, by ordinary reading, that the value is an observed figure for the whole population that the indicator covers, and that the related values are comparable.
\end{itemize}

We say that a statement is \emph{faithful to $C$} when every assertion in its content holds in $C$. Because values are displayed rounded, we read an assertion about a value at the precision at which the value is displayed (Section~\ref{sec:4.7}). Anything that a statement asserts beyond these four kinds is \emph{residue}; for example, an intensifier such as ``sharply'' asserts a size that no record gives.

\subsection{Running example}\label{sec:3.3}

Throughout the paper, our examples use annual observations of total population for Rwanda and Burundi from 2012 to 2022, taken from the World Bank's Data360 API. In this example, the set $C$ has 22 records. All of them are public, have the normal observation status of the SDMX code list \citep{sdmxstatistica2025}, and have default codes on all breakdowns, so the example raises none of the status and comparability questions that later sections treat. Table~\ref{tab:1} lists the five records used in the examples.

\begin{table}[htbp]
\centering
\small
\caption{The records of the running example cited in the text. PS is the unit code for persons.}\label{tab:1}
\begin{tabular}{llccl}
\toprule
\textbf{Record} & \textbf{Entity} & \textbf{Time} & \textbf{v*} & \textbf{Unit} \\
\midrule
c1 & BDI & 2012 & 10,071,028 & PS \\
c11 & BDI & 2022 & 13,321,097 & PS \\
c12 & RWA & 2012 & 10,829,901 & PS \\
c17 & RWA & 2017 & 12,202,060 & PS \\
c22 & RWA & 2022 & 13,651,030 & PS \\
\bottomrule
\end{tabular}
\end{table}

\subsection{The verification gap}\label{sec:3.4}

In PCN, the verification relation $R(t, c; \Pi)$ compares the numeric payload of a token $t$ with $v^{*}$ under $\Pi$. This relation therefore establishes one binding assertion per marked span, namely the value, and says nothing about the entity, period, direction or qualifiers around it. As Table~\ref{tab:2} shows, all five failure classes lie in this unchecked part.

\begin{table}[htbp]
\centering
\footnotesize
\caption{Failure classes outside numeric verification.}\label{tab:2}
\begin{tabularx}{\linewidth}{>{\raggedright\arraybackslash\hsize=0.56\hsize}X>{\raggedright\arraybackslash\hsize=1.11\hsize}X>{\raggedright\arraybackslash\hsize=1.33\hsize}X}
\toprule
\textbf{Class} & \textbf{What goes wrong} & \textbf{Example against the records of Section~\ref{sec:3.3}} \\
\midrule
Misbinding & A value is attached to the wrong entity, indicator, period or unit & ``Burundi's population was 13.7 million in 2022'' \\
Cross-wiring & Correct values are exchanged between their contexts & ``from 13.7 million in 2012 to 10.8 million in 2022'' \\
False relation & A relational or discourse word contradicts the records & ``Rwanda's population fell to 13.7 million''; ``rose, but Burundi's also rose'' \\
Unsupported residue & Content no record supports & ``rose sharply, driven by the reform'' \\
Omitted qualification & An implicit assertion is false & A forecast presented as an outcome; a figure for women presented as the national figure; a change computed across a break in the series \\
\bottomrule
\end{tabularx}
\end{table}

\subsection{Problem statement}\label{sec:3.5}

We seek an acceptance function $A$ that labels each data statement in $y$ as Verified or Unverified, together with a rendering procedure, such that the following six requirements hold.

\begin{enumerate}
\item \textbf{Claim soundness.} A Verified statement is faithful to $C$, including its implicit and discourse assertions.
\item \textbf{Coverage.} A Verified statement has no residue.
\item \textbf{Field completeness.} No field of a record behind a Verified statement is silently ignored.
\item \textbf{Fail-closed.} Every statement that is not shown to satisfy the first three requirements is Unverified.
\item \textbf{Non-spoofing.} No model output can cause a statement that $A$ does not accept to be displayed as Verified.
\item \textbf{Mechanical checking.} $A$ is deterministic and makes no call to a model.
\end{enumerate}

Note that PCN already satisfies the last three requirements for numeric spans, and claim soundness for the value alone. For the protocol to be usable in practice, we also want statements that models make about records when unconstrained to be expressible as Verified statements (\emph{expressiveness}). In addition, $A$ should apply to a prefix of $y$, so that each statement is decided when it ends and the output can be streamed (\emph{incremental operation}).

\section{Proof-Carrying Claims}\label{sec:4}

\begin{figure}[t]
\centering
\begin{tikzpicture}[font=\small, >=Latex,
  box/.style={draw=black!45, rounded corners=3pt, line width=0.6pt, align=left, inner sep=6pt, text width=6.1cm},
  note/.style={font=\footnotesize, text=black!60}]
\node[box] (records) at (0,0) {\textbf{1\; Record set $C$: source records}\\[2pt]
  {\footnotesize\color{black!60} c12\; Rwanda, population, 2012: 10,829,901\\ c22\; Rwanda, population, 2022: 13,651,030}};
\node[box, right=0.6cm of records] (model) {\textbf{2\; Model writes a claim frame}\\[2pt]
  {\footnotesize\color{black!60}\texttt{\{c12:entity\}'s \{c12:indicator\}}\\ \texttt{\{change(c12,c22):clause\}.}}};
\node[box, fill=black!6, text width=9.4cm, below=0.7cm of $(records.south)!0.5!(model.south)$] (verifier) {\textbf{3\; Verifier: five checks under policy $\Pi$, no model call}\\[3pt]
  \begin{tabular}{@{}l@{\quad}l@{}}
  References & {\footnotesize\color{black!60} every slot refers to a record in the record set}\\
  Admissibility & {\footnotesize\color{black!60} each record is classified, public and not blocked}\\
  Precondition & {\footnotesize\color{black!60} the relation is valid for these records}\\
  Binding & {\footnotesize\color{black!60} well-bound fields; subject and period shown}\\
  Coverage & {\footnotesize\color{black!60} every literal is in the function lexicon}
  \end{tabular}};
\node[box, draw=BrickRed, text width=5.3cm, below=1.0cm of verifier.south west, anchor=north west, xshift=-1.9cm] (rejected) {\textbf{Rejected: nothing is marked}\\[2pt]
  {\footnotesize\color{black!60} The failed check and its reason return to the model for a retry or a repair.}};
\node[box, draw=MidnightBlue, fill=MidnightBlue!8, line width=0.9pt, text width=6.3cm, below=1.0cm of verifier.south east, anchor=north east, xshift=1.9cm] (renderer) {\textbf{4\; Renderer writes the sentence and the mark}\\[2pt]
  {\footnotesize Rwanda's population rose from 10.8 million in 2012 to 13.7 million in 2022. \textcolor{OliveGreen}{\ding{51}}\\ \color{black!60} Certificate: records c12 and c22, relation, policy digest}};
\draw[->] (records.south) -- (records.south |- verifier.north);
\draw[->] (model.south) -- (model.south |- verifier.north);
\draw[->] ($(verifier.south west)+(2.0,0)$) -- node[left, note] {any check fails} ++(0,-1.0);
\draw[->] ($(verifier.south east)+(-2.0,0)$) -- node[right, note] {all five pass} ++(0,-1.0);
\node[note, text width=13cm, align=center] at ($(verifier.south)+(0,-3.75)$) {Shaded boxes are deterministic and form the trusted base. The model is outside it.};
\end{tikzpicture}
\caption{The PCC pipeline on the running example. The verifier (3) reads the record set (1), the frame written by the model (2) and the policy. An accepted frame is rendered and marked (4). A rejected frame returns the failed check and its reason to the model.}\label{fig:2}
\end{figure}
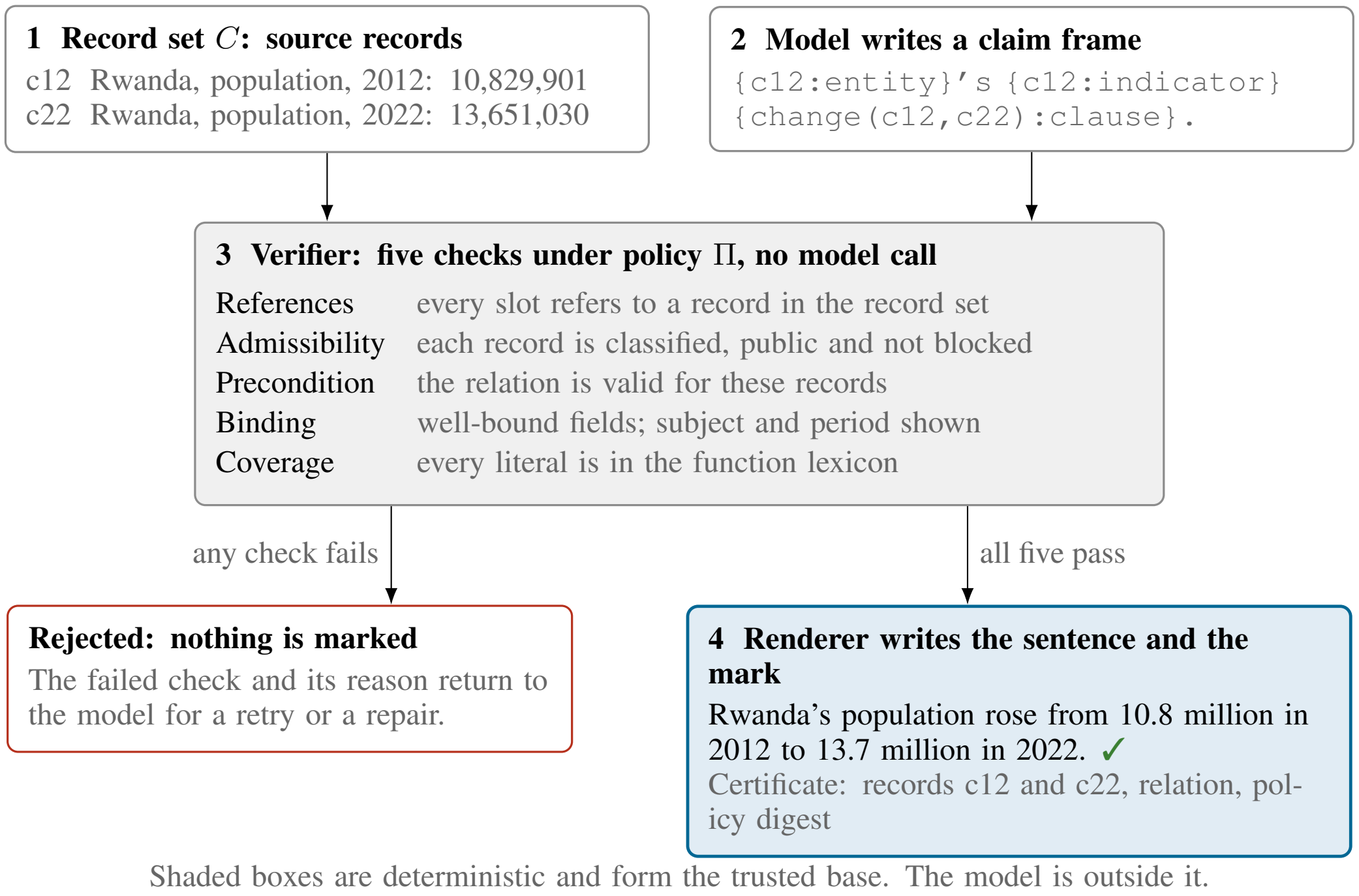

In PCC, the model cannot type an entity name, a year or a direction word inside a claim. Instead, we let the renderer write these words, and it also adds any qualifier that a cited record requires. Figure~\ref{fig:2} illustrates our pipeline on the running example.

\textbf{One claim from start to finish.} We first follow a single claim through the pipeline. Given the records of the running example, the model writes the frame

\begin{Verbatim}[breaklines=true,breakanywhere=true,fontsize=\small,frame=single,framesep=2mm,rulecolor=\color{black!25}]
<claim>{c12:entity}'s {c12:indicator} {change(c12,c22):clause}, {change(c12,c22):pct}.</claim>
\end{Verbatim}

This frame consists of four slots and three literals. Here, the first two slots, \code{\{c12:entity\}} and \code{\{c12:indicator\}}, are \emph{mentions}. These refer to a record and one of its fields, and the renderer replaces them with ``Rwanda'' and ``population''. The third slot, \code{\{change(c12,c22):clause\}}, is a \emph{relation slot}, which specifies the relation \code{change}, its two argument records and the output \code{clause}. For this slot, the verifier computes the change and the renderer writes ``rose from 10.8 million in 2012 to 13.7 million in 2022''. Similarly, the fourth slot, \code{\{change(c12,c22):pct\}}, requests a second output of the same computation, which is written as ``an increase of 26.0\%''. The remaining characters, namely the possessive, the comma and the full stop, are \emph{literals}, and these three characters are all that the model typed. As a result, the reader sees

\begin{quote}
Rwanda's population rose from 10.8 million in 2012 to 13.7 million in 2022, an increase of 26.0\%. \pccmark{}
\end{quote}

If the model had instead written \code{sharply} before the relation slot, the verifier would reject the frame, since the word is not in the lexicon of permitted literals, and the claim would be withheld.

\subsection{Field roles}\label{sec:4.1}

A sentence can be wrong because of a field that it does not mention, for example a status flag that marks the figure as a forecast. For this reason, PCC starts from the full record, and we require the policy to say what the fields are for. Table~\ref{tab:3} lists the five roles that we define, together with their treatment.

\begin{table}[htbp]
\centering
\footnotesize
\caption{Field roles and their treatment. Appendix~\ref{sec:E} gives the fields of each role in the two sources studied.}\label{tab:3}
\begin{tabularx}{\linewidth}{l>{\raggedright\arraybackslash\hsize=0.85\hsize}X>{\raggedright\arraybackslash\hsize=1.15\hsize}X}
\toprule
\textbf{Role} & \textbf{What the field says} & \textbf{Treatment} \\
\midrule
Identity & Which observation this is: the dataset, the indicator, the area, the period, the frequency and any breakdown & The arguments of a relation agree on each identity field, or it is the dimension that the relation varies. A non-default code is shown in the claim. \\
Measure & The value and how to read it: the unit, a multiplier and the published precision & The value is scaled by the multiplier. Units agree. Display shows no more decimals than the source declares, and records related to each other are published at one precision. \\
Comparability & Properties that two values must share to be set side by side, such as the data source or the aggregation method & Never shown. Records related to each other agree on each; a missing value beside a given one counts as a difference. \\
Status & Whether the value may be shown and how it must be qualified: observation status and confidentiality & Confidentiality gates display. Observation status blocks the record, forces a qualifier written by the renderer, or marks a break that no change may span. \\
Annotation & Free-text comments of the source & Kept in the claim certificate as a note. \\
Unclassified & Any other non-null field & The record is not admissible. \\
\bottomrule
\end{tabularx}
\end{table}

Its last row makes the scheme fail-closed against changes in the schema: if the source adds a field, records that have it cannot be displayed until the policy assigns this field a role.

We call a record \textbf{admissible} when it meets five conditions: it is classified, its series key (the identity codes of one observation) matches a single source row, its value is a finite number, its confidentiality code is one that may be displayed, and its status is neither blocked nor unknown to the policy.

\subsection{Claim frames}\label{sec:4.2}

We define a claim frame $\varphi$ as a finite sequence of elements of three kinds.

\begin{itemize}
\item A \textbf{mention} refers to one record and a non-empty subset of its fields, for example \code{\{c22:entity\}} or \code{\{c22:value,time\}}. This phrase is rendered contiguously, and a mention cannot draw on two records.
\item A \textbf{relation slot} refers to a relation instance and one of its outputs, for example \code{\{change(c12,c22):clause\}}. Where the policy declares several surface forms for an output, the model may pick one of them, as in \code{\{change(c12,c22):clause|grew\}}. If the form is not declared for the computed result, the verifier rejects it.
\item A \textbf{literal} is a string typed by the model.
\end{itemize}

In an answer, the model emits frames inside claim tags and unmarked prose outside them.

\subsection{Relations}\label{sec:4.3}

PCC uses relations to assert facts about several records at once. Formally, a relation $\rho$ of arity $k$ is a decidable precondition together with a total computable function on the tuples that satisfy it:
\[\rho = (\mathrm{pre}_\rho,\ f_\rho), \qquad \mathrm{pre}_\rho : C^k \to \{0,1\}, \qquad f_\rho : \{\bar c \in C^k : \mathrm{pre}_\rho(\bar c) = 1\} \to V\]
Each relation has a \textbf{dimension signature}, which lists the identity dimensions on which its arguments must agree and the one on which they differ. In addition, a relation may impose a \textbf{metadata condition} that the source must assert, for example the completeness of a set or a \emph{comparability group}, a declaration that two indicators may be compared.

\textbf{Role-bearing outputs.} We distinguish two kinds of output, and the distinction prevents cross-wiring. We call an output \textbf{role-bearing} if it is a sentence shape whose truth depends on which argument plays which role, as it does for a direction or an ordering. Such an output writes the fields on which the arguments differ, and it writes them in role order. For a change, these fields are the two values and the two periods, so the output itself writes ``from 10.8 million in 2012 to 13.7 million in 2022''. Mentions, in contrast, are restricted to the fields that the arguments share (Section~\ref{sec:4.5}). As a consequence, a differing field can reach the text only through a role-bearing output, where the renderer cannot attach it to the wrong argument.

A \textbf{size} output, on the other hand, is a scalar phrase such as a difference or a percentage, and it follows the role-bearing output whose size it gives. This is why a frame may contain at most one relation instance, which contributes one role-bearing output.

\textbf{Realizations.} We also let a relation offer several role-bearing outputs for one computed result, and we call these alternative word orders of the same assertion \emph{realizations}. For example, a change has four: ``rose from 10.8 million in 2012 to 13.7 million in 2022'', ``rose to 13.7 million in 2022 from 10.8 million in 2012'', ``rose by 2.8 million between 2012 and 2022'', and ``stood at 13.7 million in 2022, up from 10.8 million in 2012''. By choosing among them, the model can set the emphasis and word order of the sentence, while the renderer still writes the fact-bearing words.

Table~\ref{tab:4} lists the twelve relations of our library, and Appendix~\ref{sec:B} gives all their outputs with worked examples.

\begin{table}[htbp]
\centering
\footnotesize
\caption{The relation library.}\label{tab:4}
\begin{tabularx}{\linewidth}{>{\raggedright\arraybackslash\hsize=0.55\hsize}X>{\raggedright\arraybackslash\hsize=1.15\hsize}X>{\raggedright\arraybackslash\hsize=1.15\hsize}X>{\raggedright\arraybackslash\hsize=1.15\hsize}X}
\toprule
\textbf{Relation} & \textbf{Arguments and precondition} & \textbf{Role-bearing outputs} & \textbf{Size outputs} \\
\midrule
change(a, b) & One series at two periods, a earlier; no break in the series between them & Four realizations; multiple (``roughly doubled''); a continuation form (Section~\ref{sec:4.6}) & absolute, percentage, percentage points, both, fold (``less than a quarter of its 2011 level'') \\
path(a, b, c, \ldots{}) & One series at three to six periods in order; no leg passes over a reversal at displayed precision & ``rose from \ldots{} to \ldots{}, fell to \ldots{} and then rose to \ldots{}'' & None \\
trend(a, b) & One yearly series; every year between a and b is in C & ``rose in 7 of the 10 years between \ldots{}'', ``rose in every year between \ldots{}'' & None \\
extreme(a, b) & As trend & ``peaked at \ldots{} in \ldots{}'', ``was at its lowest in \ldots{}'', ``ranged from \ldots{} to \ldots{}'' & None \\
cmp(a, b) & Differ on exactly one identity dimension other than time; across indicators, the source declares the pair comparable & Three realizations that write both arguments and both values & difference, ratio \\
cmpchange(a1, a2; b1, b2) & One indicator in two entities over the same two periods; both moved in the same direction & ``rose more in \ldots{} than in \ldots{} in percentage terms: \ldots{} against \ldots{}'' (also absolute, percentage points) & None \\
order(a, b, c, \ldots{}) & Three to six records at one period that differ only in the entity, or only in the indicator within a declared comparability group & A list of values; a ranked list of the leading records of their kind in C (``was highest in \ldots{}, followed by \ldots{}'') & None \\
changes(a1, a2; b1, b2; \ldots{}) & Two to five changes over the same two periods, differing only in the entity or only in the indicator & A list of changes; ``all rose'' when every series moved one way & None \\
comove(a1, a2; b1, b2) & Two indicators of one entity over the same two periods, differing in the indicator only & ``both rose'', or ``\ldots{} rose while \ldots{} fell, between \ldots{} and \ldots{}'' & None \\
rank(a; S) & Members differ in the entity only; the source declares S complete for a named group & ``had the k-th highest \ldots{} among \ldots{}'' & k of n \\
share(a, b) & Differ in the indicator only; the source declares b the total of a; a is not negative and b is positive & ``accounted for p\% of \ldots{}'' & p \\
ratio(a, b) & Differ in the indicator only; the source declares the derived measure and its unit & ``the derived measure was z'' & z \\
\bottomrule
\end{tabularx}
\end{table}

Three of these relations, \code{trend}, \code{extreme} and \code{path}, make statements about the periods between their arguments. They are therefore computed over a \emph{window}, i.e., the records of the series from the first argument to the last. Because the verifier builds the window itself, the model cannot leave out a year in which the series moved the other way, and the verifier cites and checks the records in the window.

\subsection{Policy}\label{sec:4.4}

We collect everything that the guarantee trusts about vocabulary and data in the policy $\Pi$. The operator declares this policy, which consists of seven parts.

\begin{itemize}
\item \textbf{Field roles} (Table~\ref{tab:3}) and the set of default codes.
\item \textbf{Status rules.} They list the confidentiality codes that may be displayed, the statuses that need no qualifier, the statuses that mark a break in a series, and the statuses that block display. In addition, they map the remaining statuses to qualifier words, e.g., ``estimate'', ``forecast'' and ``provisional''. If this policy does not list a status, records with that status are not displayed.
\item \textbf{Numeric policy.} We fix the number of decimals per unit. For a relation, the renderer raises it, up to a declared maximum, where values that differ as published would otherwise print the same (Section~\ref{sec:4.7}), and it never exceeds the precision of the source. In addition, the numeric policy sets the scale words and the rule of Section~\ref{sec:4.7} for differences.
\item \textbf{Function lexicon $L$.} This is the finite set of strings that the model may type as literals. In our default policy, the lexicon has 18 members: eight articles and prepositions (the, a, an, of, in, for, at, with), four copulas (was, were, is, are), the possessive, and five punctuation marks. We deliberately exclude from it negations, quantifiers, modals, intensifiers, role markers (``from'', ``to'', ``than'', ``between'') and content words, because these would let the model assert something that the renderer did not compute.
\item \textbf{Connectors.} A set $K$ of plain connectors (``and'' and the semicolon), disjoint from $L$, and a map from \emph{licensed} connectors to conditions (Section~\ref{sec:4.6}).
\item \textbf{Lexicalization $\lambda$.} Display labels for codes, verb sets for a rise and a fall, and comparatives, together with a rule that selects among them by the kind of unit. For example, under this rule an amount ``grew'' and is ``larger'', while a rate ``rose'' and is ``higher''.
\item \textbf{Approximation.} One hedge word (``about'') and a tolerance $\tau$, which is 5\% by default. When the model requests it, the renderer rounds a figure and writes the hedge before it. If no round value lies within $\tau$ of the record value, the renderer writes the exact figure.
\end{itemize}

\subsection{Acceptance and rendering}\label{sec:4.5}

The verifier accepts a frame when it passes five checks.

\begin{enumerate}
\item \textbf{References.} Every record that the frame cites is in $C$.
\item \textbf{Admissibility.} Every cited record is admissible (Section~\ref{sec:4.1}).
\item \textbf{Precondition.} The precondition of the relation holds for its arguments, and the arguments are comparable.
\item \textbf{Binding.} The frame is well-bound and complete, two conditions that we define below.
\item \textbf{Coverage.} Every literal is in the lexicon $L$.
\end{enumerate}

Formally, with $\mathrm{rec}(\varphi)$ the set of records that the frame cites (including the window of a window relation) and $\mathrm{lit}(\varphi)$ its set of literals,
\[\begin{aligned}
A(\varphi, C; \Pi) = \mathrm{Verified} &\iff \\
&\quad \underbrace{\mathrm{rec}(\varphi) \subseteq C}_{\text{references}} \\
&\quad \wedge \underbrace{\forall c \in \mathrm{rec}(\varphi):\ \mathrm{adm}_\Pi(c)}_{\text{admissibility}} \\
&\quad \wedge \underbrace{\mathrm{pre}_\rho(\bar c) \wedge \mathrm{comp}_\Pi(\bar c)}_{\text{precondition}} \\
&\quad \wedge \underbrace{\mathrm{wb}_\Pi(\varphi) \wedge \mathrm{cpl}_\Pi(\varphi)}_{\text{binding}} \\
&\quad \wedge \underbrace{\forall w \in \mathrm{lit}(\varphi):\ w \in L}_{\text{coverage}}
\end{aligned}\]
where $\mathrm{adm}_\Pi$ is admissibility, $\mathrm{comp}_\Pi$ is comparability, and $\mathrm{wb}_\Pi$ and $\mathrm{cpl}_\Pi$ are the well-bound and complete conditions. To keep the verifier fail-closed, we count an error raised by any check as a rejection.

\textbf{Comparability.} We define the condition $\mathrm{comp}_\Pi$ by five requirements on the records that a relation sets against each other: they share one unit, they agree on all comparability attributes, they are published at one precision, no break in the series lies inside a change, and the calendar order of their periods is known. For a break, our test looks at all records of the series in $C$, including those between the two arguments, since a break in an intermediate year makes the change between the endpoints meaningless. In addition, the precondition check requires that a surface form be declared for the computed result and that a licensed connector satisfy its condition (Section~\ref{sec:4.6}).

\textbf{Well-bound frames.} We call a frame \emph{well-bound} in one of two cases. In the first case, it has no relation slot and cites exactly one record. In the second case, it has exactly one relation instance, it cites no record besides the arguments of that instance, and its mentions show no field on which the arguments differ. In addition, we read a mention of a further record as a mention of one of the frame's own records, provided that it shows no value and shows only codes that are identical in the two records. This case is an \emph{equal mention}.

\textbf{Complete frames.} We call a frame \emph{complete} when it shows the entity, the indicator, the period and any non-default identity code of each cited record. Either a mention or a role-bearing output may show them. For a frame without a relation, we further require that it show a value and that it mention a period only after ``in'' or ``for'', so that a year cannot stand where the reader expects a value.

\textbf{Rendering.} Once the verifier accepts a frame, the renderer replaces mentions and relation slots by strings taken from $\lambda$ and the realizations, and it formats values under the numeric policy. When a cited record has a status with a qualifier, the renderer appends the qualifier inside the sentence and, if several records are cited, says which one it applies to. For example, if the source flagged the 2022 figure as an estimate, the frame that opens Section~\ref{sec:4} would end with ``\ldots{} to 13.7 million in 2022, an increase of 26.0\% (2022 estimate).''

\subsection{Composition}\label{sec:4.6}

\textbf{Statements and joins.} A single frame asserts one fact, but an answer usually connects several. We therefore define a statement as a sequence of frames inside one claim tag, separated by joins. Here, a join is a plain connector from $K$, a full stop between two frames, or a licensed connector. Such a statement is accepted when all of its frames are accepted and all of its joins are admitted.

\textbf{Carried subject.} A frame that mentions no entity and no indicator \emph{continues} the frame before it, provided that both cite the same series, and the renderer supplies the reference to the subject. For example, the statement \code{\{c12:entity\}'s \{c12:indicator\} \{change(c12,c17):clause\}. \{change(c17,c22):to\}.} renders as ``Rwanda's population rose from 10.8 million in 2012 to 12.2 million in 2017. It rose to 13.7 million in 2022 from 12.2 million in 2017.'' Because the renderer writes the pronoun for an identical series alone, the pronoun asserts exactly what the full subject would. We do not pass a subject from one claim to the next, so that the verified rendering of a claim can be read on its own.

\textbf{Licensed connectors.} Since a connective such as ``but'' makes a discourse assertion (Section~\ref{sec:3.2}), we cannot admit it as a plain join. PCC therefore maps such connectors to a \emph{condition}, and the verifier admits a connector only when its condition holds between the two frames it joins (Table~\ref{tab:5}). These conditions are predicates over the cited subjects, the period and the asserted direction of an accepted frame. In the running example, the verifier admits ``while'' between the changes of the two countries but rejects ``but'' in the same place, because both populations rose.

\begin{table}[htbp]
\centering
\small
\caption{Licensed connectors and their conditions.}\label{tab:5}
\begin{tabularx}{\linewidth}{lc>{\raggedright\arraybackslash\hsize=1.00\hsize}X}
\toprule
\textbf{Connector} & \textbf{Condition} & \textbf{Definition over the joined frames $\varphi_1, \varphi_2$} \\
\midrule
then & sequence & $\varphi_1$ and $\varphi_2$ cite the same series, and $\varphi_2$ gives a change whose first period is the last period of $\varphi_1$ \\
while, whereas & meanwhile & The subjects of $\varphi_1$ and $\varphi_2$ (entity, indicator, breakdown) are disjoint, and the two frames cover the same period \\
but & contrast & One of $\varphi_1, \varphi_2$ asserts a rise and the other a fall \\
\bottomrule
\end{tabularx}
\end{table}

After ``then'', a \emph{continuation} of \code{change} gives the new value alone, since the frame before this continuation has already given the old one. The set of conditions is closed, and none of the three expresses a reason. Consequently, an operator cannot admit causal and concessive connectives such as ``because'', ``so'' and ``although'' by configuration.

\subsection{Display consistency}\label{sec:4.7}

Readers check a sentence against the figures printed in it, so the words of a claim must agree with those figures. Suppose, for example, that a population moves from 10,810,000 to 10,840,000. At one decimal both values print as ``10.8 million''. A sentence that calls the movement ``an increase'' then contradicts the printed figures, whereas a sentence that calls it ``unchanged'' is false of the records. We resolve this conflict with a display-consistency rule.

\begin{quote}
\textbf{Display-consistency rule.} Any word that expresses a direction, an ordering, an extreme or a tie is decided on the values as they are displayed, and the values that a relation sets against each other are displayed at a precision at which values that differ as published print differently.
\end{quote}

Here, a value \emph{as published} is the record value rounded to the precision that the source declares for it, or the record value itself if there is none. We write $d_\Pi(c)$ for the value of record $c$ rounded as it is displayed. To apply this rule, the renderer starts from the decimals that the numeric policy fixes for the unit. When two records of a relation instance differ as published but have equal $d_\Pi$, it raises the precision of the whole instance one decimal at a time, up to a set maximum and never beyond the precision of the source. With this adjustment, the example above reads ``rose from 10.81 million in 2012 to 10.84 million in 2022''. If they still print the same at the largest precision allowed, no word can compare them, and we refuse the relation instance. Once the precision is fixed, we decide words on the displayed values: a change from $a$ to $b$ is a rise when $d_\Pi(b) > d_\Pi(a)$ and ``unchanged'' when the two are equal, an absolute difference is $d_\Pi(b) - d_\Pi(a)$, a peak is the maximum of $d_\Pi$ over the window, and two periods with equal $d_\Pi$ are a tie. Because rounding preserves order, these words are true of the displayed values and of the values as published.

Percentages and ratios are an exception to this rule. We compute them on the exact values, because rounding the levels first would distort them, and we take their direction from $d_\Pi$. We print such a figure only when the figure that the displayed values imply lies within $\tau$ of it, as a relative deviation, and refuse the output otherwise.

A second exception is an output that prints a size without the levels behind it, as in ``rose by 2.8 million between 2012 and 2022''. Such a sentence contains no levels for the size to agree with, so the size is the exact change rounded once, as a percentage is. A count, as in ``rose in 7 of the 10 years'', cannot be rounded, so we print it only when the count between the displayed values equals the count between the values as published, and refuse it otherwise.

Since a relation instance prints all its values at one precision, which may not exceed the precision that the source declares for any of them, we also require the records that a relation sets against each other to be published at one precision (Table~\ref{tab:3}).

To illustrate, Rwanda's population in the running example rose by 2.82 million. When printed beside the levels, the size is ``2.9 million'', the difference of the printed levels; when printed without them, it is ``2.8 million''. The percentage is the exact 26.0\%, printed because the 26.9\% that the printed levels imply is within $\tau$ of it.

The rule refuses some true statements. When the source gives no precision and two values differ by less than the largest precision can show, no word compares them. For example, in the Eurostat records of Section~\ref{sec:8.6}, Poland's population was 38,062,718 in 2011 and 38,062,535 in 2013, and no trend or extreme over those years is accepted. Refusals also arise when the renderer raises the precision of an instance for one pair of values, because small movements elsewhere in its window then become visible, and we refuse a \code{path} leg that passes over one of them.

\subsection{User contract}\label{sec:4.8}

For a reader, a PCC mark on a span means that the renderer wrote all fact-bearing words in the span from the cited records, and that all relational and connective words were computed from those records under a declared relation or condition that held. It also means that all fields of those records were shown, checked for agreement, gated, qualified or recorded in the certificate, and that the span contains no other content.

Our guarantees apply to the verified rendering, which the display layer may shorten (Remark~\ref{thm:displayed}). Text outside a marked span has no guarantee, even when it stands in the same sentence as one.

\section{Correctness Guarantees}\label{sec:5}

Throughout this section, we let $\sigma$ be a statement made of frames $\varphi_1, \ldots, \varphi_n$, $C$ a record set and $\Pi$ a policy. Our results are conditional on the assumptions of Section~\ref{sec:5.1} and make no assumption about the model; we prove them in Appendix~\ref{sec:A}. We test empirically, in Section~\ref{sec:8.3}, whether a declared vocabulary satisfies the assumptions and whether the implementation follows the protocol.

\subsection{Assumptions}\label{sec:5.1}

\begin{itemize}
\item \textbf{A1 (inert lexicon).} No string in $L$ or $K$ contributes an assertion.
\item \textbf{A2 (faithful surface forms).} All strings in $\lambda(x)$ denote $x$. Each realization of a role-bearing output expresses exactly that output, with its arguments in role order. Each qualifier word denotes the status under which it is listed.
\item \textbf{A3 (correct relations).} Each $f_\rho$ computes the quantity that its relation stands for.
\item \textbf{A4 (correct roles).} Each field is assigned the role that matches its meaning in the source, and the tables of statuses and default codes match the code lists of the source.
\item \textbf{A5 (faithful conditions).} Each licensed connector denotes its declared condition, and the hedge word denotes a deviation of at most $\tau$.
\end{itemize}

Together, we call A1 to A5 the \emph{trusted base}. This base is finite, declared before generation and independent of any model or query.

Table~\ref{tab:6} summarizes the assumptions behind the results. In particular, soundness rests on A2 and A3, binding on A2 and A4, coverage on A1, qualification and field completeness on A4, and composition on A1 and A5, whereas fail-closed rests on no assumption.

\subsection{Core properties}\label{sec:5.2}

\begin{theorem}[Claim soundness]\label{thm:5.1}
If $A(\varphi, C; \Pi) = \mathrm{Verified}$, then all binding assertions in the rendered span hold in $C$, and all relational assertions hold. A percentage or a ratio is computed on the reference values; it takes its direction from the displayed values and is within $\tau$ of the figure they imply. Every other relational assertion holds of the displayed values $d_\Pi$, and each word that expresses a direction, an ordering, an extreme or a tie also holds of the values as published.
\end{theorem}

\begin{corollary}[Internal consistency]\label{thm:5.2}
No relational word in a Verified statement contradicts a value displayed in it.
\end{corollary}

\begin{theorem}[Coverage]\label{thm:5.3}
If $A(\varphi, C; \Pi) = \mathrm{Verified}$, the rendered span has no residue: its content consists only of assertions contributed by its mentions, its relation slots, and the qualifiers and subject references written by the renderer.
\end{theorem}

\begin{theorem}[Binding and identification]\label{thm:5.4}
If $A(\varphi, C; \Pi) = \mathrm{Verified}$, then (i) no assertion in the rendered span attributes a field value to a record that does not have it, (ii) each role of a relation is filled by the argument declared for it, and (iii) the entity, the indicator, the period and all non-default identity dimensions of each cited record are given in the span or, for a continuing frame, in the frame that it continues within the same statement.
\end{theorem}

\begin{theorem}[Qualification]\label{thm:5.5}
If $A(\varphi, C; \Pi) = \mathrm{Verified}$, then (i) each cited record is public and has a status that the policy allows to be shown, (ii) for each cited record whose status has a qualifier, the rendered span contains that qualifier, and (iii) if $\varphi$ relates values of a series across periods, no record of that series in $C$ between those periods is flagged as a break, and all related records agree on all comparability attributes.
\end{theorem}

\begin{theorem}[Field completeness]\label{thm:5.6}
Let $c$ be a record cited by a Verified frame and $f$ any non-null field of $c$. Then exactly one treatment of Table~\ref{tab:3} applies to $f$, according to its role, and no field of $c$ is ignored.
\end{theorem}

\begin{theorem}[Composition]\label{thm:5.7}
If all frames of $\sigma$ are accepted and all joins are admitted, then the content of the rendered statement is the union of the contents of its frames and the conditions of its licensed connectors, each of those conditions holds of the frames it joins, and Theorems~\ref{thm:5.1} to \ref{thm:5.6} hold for $\sigma$.
\end{theorem}

Together, Theorems~\ref{thm:5.1} to \ref{thm:5.7} exclude the five failure classes of Section~\ref{sec:3.4}. Theorem~\ref{thm:5.4} excludes misbinding and cross-wiring, Theorems~\ref{thm:5.1} and \ref{thm:5.7} exclude false relations, Theorem~\ref{thm:5.3} excludes unsupported residue, and Theorems~\ref{thm:5.4}(iii), \ref{thm:5.5} and \ref{thm:5.6} exclude omitted qualification.

\textbf{What the results establish.} We designed each check to enforce one guarantee, so several proofs only point to the check that enforces it. The renderer is the only writer of slot text and runs only after the checks have passed, so a fact-bearing word is always a function of checked records, while the literals come from a lexicon that by A1 asserts nothing. Coverage and field completeness therefore follow almost directly from the coverage and admissibility checks, and fail-closed from the order of checking and rendering. Binding (Theorem~\ref{thm:5.4}), by contrast, rests on the design of the outputs. It holds because mentions may show only fields that the arguments share, which have one value for every argument, while a field on which the arguments differ is written only by a role-bearing output in role order. A template system whose templates mention records freely does not have this property. The soundness of direction, ordering and extreme words (Theorem~\ref{thm:5.1} and Corollary~\ref{thm:5.2}) needs the display-consistency rule: rounding preserves order, and precision is raised until values that differ as published print differently, so a word decided on the printed values is also true of the published ones. A relation can compute the right quantity and still contradict the printed figures, so this step does not follow from A3. Composition (Theorem~\ref{thm:5.7}) follows by induction over the frames of a statement, with the carried subject and the connector conditions evaluated on accepted frames.

In this way, the theorems reduce the correctness of every marked claim, for any model and any answer, to the correctness of a finite vocabulary that is enumerated mechanically (Section~\ref{sec:7}) and reviewed once, so the soundness of a marked claim depends on A1 to A5. Of these, A3 and A4 can be checked against the code and the source's code lists, but A1, A2 and A5 concern how readers understand declared words and cannot be proved. We therefore test them by adversarial search with oracles that read the rendered sentences (Section~\ref{sec:8.3}).

\begin{theorem}[Fail-closed]\label{thm:5.8}
A span is displayed as Verified only if it is the rendering of an accepted statement. A statement with an unresolved reference, an inadmissible record, a failed precondition, an ill-bound or incomplete frame, a literal outside $L$ or an unadmitted join is labeled Unverified, as is all text outside claim tags.
\end{theorem}

We also show that acceptance is monotone in the policy: a statement accepted under a stricter policy is also accepted under a looser one. As a result, an operator who tightens a policy can withhold marks but cannot add one (Lemma~\ref{thm:5.9} in Appendix~\ref{sec:A}).

\subsection{Relation to PCN}\label{sec:5.3}

\begin{proposition}[PCN as a special case]\label{thm:5.10}
Consider frames that consist of a single mention showing only the value field, with no relation slot and no literal, under a policy whose status rules admit all records and whose completeness condition is switched off. Let $\lambda$ map $v^{*}$ to the set of numeric strings that the policy of PCN accepts for it. Then a numeric token $t$ is PCN-verified against record $c$ if and only if $t$ is a possible rendering of that frame:
\[R_{\mathrm{PCN}}(t, c; \Pi) = 1 \iff t \in \lambda_\Pi(c.v^{*})\]
\end{proposition}

However, under the default policy of PCC the same frame is rejected, because it gives no entity, indicator or period. PCC also rejects it for a record that is confidential, missing or broken down by sex, age or area, where PCN would mark the number.

\subsection{Robustness and incremental operation}\label{sec:5.4}

In Appendix~\ref{sec:A.3}, we prove that no string that the model emits can cause a span to be displayed as Verified unless it is an accepted statement, and that no model output can remove a qualifier (Theorem~\ref{thm:5.11}). We also prove that a statement is displayed as Verified in a stream exactly when $A$ accepts the closed statement, and that the early check reports no failure for a prefix of an accepted statement (Proposition~\ref{thm:5.12}). Finally, acceptance of a frame runs in time linear in its length plus the cost of one precondition, with no model call (Proposition~\ref{thm:5.13}).

\subsection{What is not guaranteed}\label{sec:5.5}

\begin{remark}[Displayed form]\label{thm:displayed}
The results of this section concern the verified rendering of a statement. What the reader sees is its displayed form, which the reductions of Section~\ref{sec:6.1} may shorten. Because presentation code computes these reductions, the theorems do not cover them. The certificate contains the verified rendering.
\end{remark}

\begin{remark}[Query independence]\label{thm:5.14}
$A$ does not take the query $q$ as input. A Verified statement can be faithful to $C$ and still use the wrong indicator for the question, an unrepresentative choice of periods, or a record that is itself wrong. PCC certifies that a claim agrees with the records it cites, and its guarantee does not extend to relevance, completeness or the truth of the records.
\end{remark}

Similarly, the test for a break and the window relations consider only records in $C$. As a result, a break flagged on an observation that was never retrieved is invisible to the verifier.

\section{The Presentation Layer}\label{sec:6}

Verification alone does not determine what the reader sees. The presentation layer turns the output of the model into displayed text, and no other component draws a mark.

\subsection{Verification of a streamed answer}\label{sec:6.2}

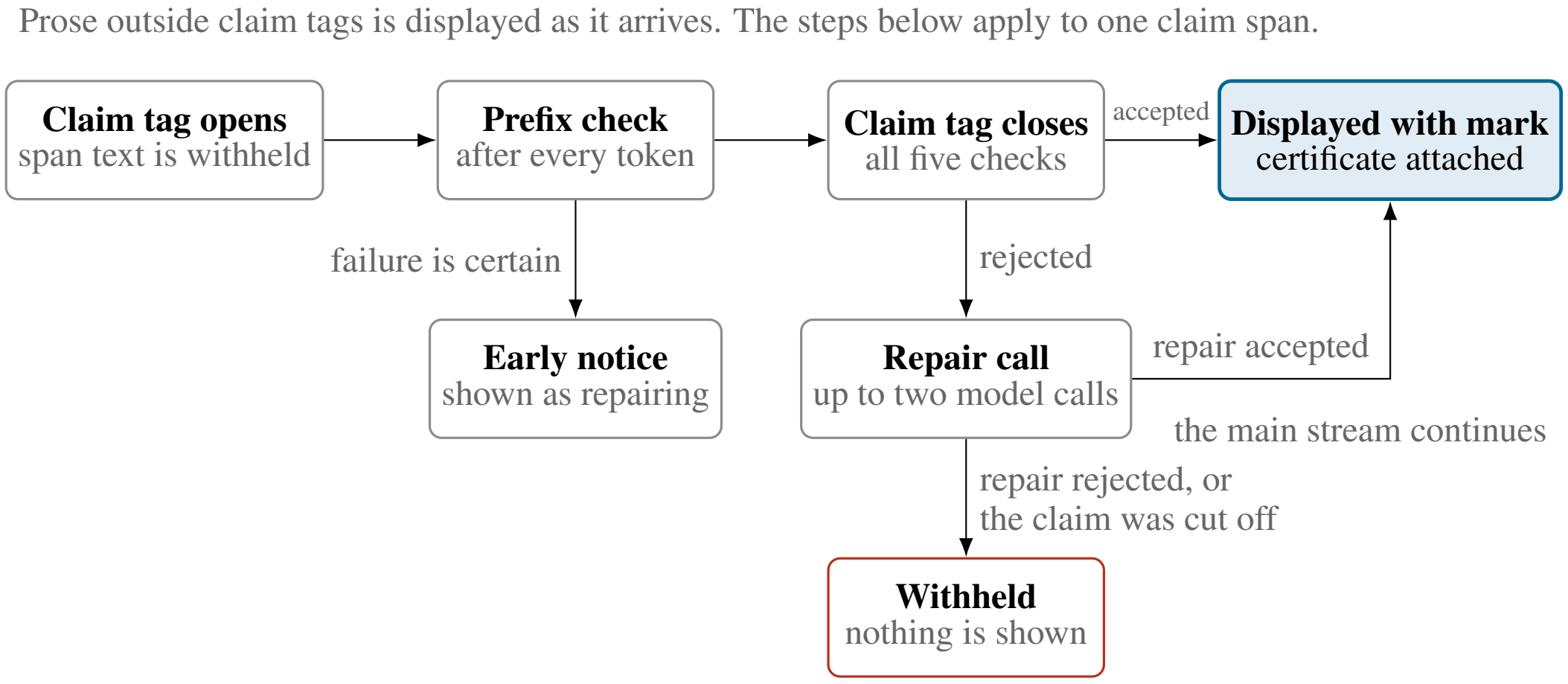
\begin{figure}[t]
\centering
\begin{tikzpicture}[font=\small, >=Latex, node distance=1.05cm and 1.0cm,
  stp/.style={draw=black!45, rounded corners=3pt, line width=0.6pt, align=center, minimum width=2.45cm, minimum height=1.05cm, inner sep=3pt},
  note/.style={font=\footnotesize, text=black!60}]
\node[stp] (open) {\textbf{Claim tag opens}\\[-1pt]{\footnotesize\color{black!60} span text is withheld}};
\node[stp, right=of open] (prefix) {\textbf{Prefix check}\\[-1pt]{\footnotesize\color{black!60} after every token}};
\node[stp, right=of prefix] (close) {\textbf{Claim tag closes}\\[-1pt]{\footnotesize\color{black!60} all five checks}};
\node[stp, right=of close, draw=MidnightBlue, fill=MidnightBlue!8, line width=0.9pt] (shown) {\textbf{Displayed with mark}\\[-1pt]{\footnotesize certificate attached}};
\node[stp, below=of prefix] (early) {\textbf{Early notice}\\[-1pt]{\footnotesize\color{black!60} shown as repairing}};
\node[stp, below=of close] (repair) {\textbf{Repair call}\\[-1pt]{\footnotesize\color{black!60} up to two model calls}};
\node[stp, below=of repair, draw=BrickRed] (withheld) {\textbf{Withheld}\\[-1pt]{\footnotesize\color{black!60} nothing is shown}};
\draw[->] (open) -- (prefix); \draw[->] (prefix) -- (close);
\draw[->] (close) -- node[above, note, font=\scriptsize] {accepted} (shown);
\draw[->] (prefix) -- node[left, note] {failure is certain} (early);
\draw[->] (close) -- node[right, note] {rejected} (repair);
\draw[->] (repair) -| node[pos=0.25, above, note] {repair accepted} (shown);
\draw[->] (repair) -- node[right, note, align=left] {repair rejected, or\\the claim was cut off} (withheld);
\node[note, anchor=west] at ($(repair.east)+(0.25,-0.45)$) {the main stream continues};
\node[note, anchor=west] at ($(open.north west)+(0,0.5)$) {Prose outside claim tags is displayed as it arrives. The steps below apply to one claim span.};
\end{tikzpicture}
\caption{Verification of one claim span in a streamed answer. The span is withheld until the verifier accepts it. A rejected span is repaired by a separate call while the main stream continues.}\label{fig:3}
\end{figure}

Chat interfaces display answers as they are generated, so we designed the stream processor to consume the output of the model token by token (Figure~\ref{fig:3}). The processor passes prose outside claim tags on as it arrives, after removing mark characters and stray tags. When a claim tag opens, the text of the span is withheld, since a partial claim could show words that verification later rejects. While the span is open, the processor applies a prefix procedure $P$ after each token, which reports a failure only if the failure holds for all completions of the prefix (Proposition~\ref{thm:5.12}). Once the tag closes, the processor applies $A$ and displays an accepted statement with its mark. If the statement is rejected, the processor passes it to a separate \emph{repair} call, which receives the failed checks and runs while the main stream continues. The rewritten claim is itself subject to $A$. If it is rejected, a second call receives its failures, and if that rewrite is also rejected, the claim stays withheld.

\subsection{Display reductions}\label{sec:6.1}

By Theorem~\ref{thm:5.4}, a verified rendering always gives the entity, the indicator and the period. This means that an answer of several claims rendered this way restates the country and a long indicator label in all sentences, whereas the answers that models wrote without verification in Section~\ref{sec:8.1} usually mention a subject once. To avoid this repetition, the display layer derives a shorter \emph{displayed form} from the verified rendering, by four reductions. For example, this layer uses a short label after the first full mention of an indicator, or ``Its'' for a claim that follows a claim about the same country. Importantly, a reduction adds no fact-bearing word: it removes, or replaces by ``Its'', a word whose referent is fixed by text already displayed. Appendix~\ref{sec:F.1} gives the reductions and their conditions.

\subsection{Certificates}\label{sec:6.3}

For auditing, accepted statements yield certificates. A certificate is plain data with the frame, the verified rendering, each cited record with its digest, each relation instance with its exact outputs, and the digest of the policy, so anyone who has the records and the policy can check the statement again (Appendix~\ref{sec:F.2}).

\section{Implementation}\label{sec:7}

We implemented the protocol as a Python package with a core and one adapter per source. To keep verification separate from generation, a test on the import graph checks that no module on the acceptance path or in the presentation layer imports code that calls a model.

\textbf{Source adapters.} Each adapter defines the role table, code lists, units and labels of one source, and no other part of our package depends on the source. There are adapters for the World Bank's Data360 API and for Eurostat's SDMX interface (Appendix~\ref{sec:E}).

\textbf{Pipeline.} To answer a question, a model first turns the question into retrieval requests, and for each request it picks an indicator from the search results of the source or declines. Our pipeline then fetches the observations, which become records. From these records, a model writes the answer in claim frames, and the verifier checks the claims, either in batch with up to two retries or in a stream with repair. Along with the records, the writer receives notes that the pipeline computes from them, e.g., the periods at which a series breaks.

\textbf{Keeping the trusted base reviewable.} We generate both the writing prompt and an inventory of the trusted base from the code, so that neither can drift from it. The prompt is generated from the policy, and the verifier itself renders its examples, so the prompt cannot describe a sentence the verifier would not write. The inventory file lists the vocabulary on which A1 to A5 depend, and a new word, relation or connector shows up as a change to this file (Appendix~\ref{sec:F.3}).

\section{Evaluation}\label{sec:8}

We evaluate the protocol and its implementation on the following research questions.

\begin{itemize}
\item \textbf{RQ1 (Coverage).} Which statements do models make about records when they are unconstrained, and how many of them can the relation library express?
\item \textbf{RQ2 (Frame validity).} Can current models write frames that are accepted?
\item \textbf{RQ3 (Soundness of the implementation).} Does the verifier accept any statement whose rendering is false, cross-wired or ambiguous?
\item \textbf{RQ4 (Comparison).} How often do other schemes accept false statements whose numbers are all correct, and what do PCC's checks add to a system that fills templates from a plan?
\item \textbf{RQ5 (Second source).} Does the protocol carry over to another statistical source without changes to the verifier, and do the status rules work on real flags?
\end{itemize}

\textbf{Common setup.} RQ1 to RQ4 use observations from the World Bank's Data360 API \citep{worldbank2026}, and RQ5 uses observations from Eurostat \citep{eurostat2026}. Four hosted models (claude-sonnet-5.5, claude-haiku-5.5, gpt-6.2-sol and gpt-6-luna) were run at temperature 0. Because the verifier is deterministic, acceptance decisions can be reproduced from the stored model outputs, and all decisions we report are those of the implementation described in this paper.

\subsection{RQ1: Coverage of unconstrained answers}\label{sec:8.1}

We first ask whether the relation library covers what models say when they answer without frame syntax or verification. We find that it can express 90\% of the statements that such answers make about records, on questions that the library was not designed from.

\textbf{Method.} We designed the library from a corpus of unconstrained answers, in which four models answered 15 questions from a table of records, with no frame syntax, and one model annotated the 646 statements by kind and by correctness against the records. To measure coverage on data the design did not see, we repeated the procedure on 250 questions of the 1,000-question set of Section~\ref{sec:8.2}, which were written without knowledge of the protocol. Two models (claude-sonnet-5.5 and gpt-6.2-sol) answered them from the same records without frame syntax or verification, and claude-sonnet-5.5 annotated the 500 answers with the same instructions. A statement counts as covered when its kind is one the library expresses: a level, a change, a path, a trend, a peak or low, a comparison, a comparison of changes or a co-movement.

\begin{table}[htbp]
\centering
\footnotesize
\caption{Kinds of statement in unconstrained answers: the design corpus of 15 questions and the held-out corpus of 250 questions.}\label{tab:8}
\begin{tabularx}{\linewidth}{>{\raggedright\arraybackslash\hsize=1.00\hsize}Xccc}
\toprule
\textbf{Kind of statement} & \textbf{Design (646)} & \textbf{Held-out (2,702)} & \textbf{Relation} \\
\midrule
Change between two periods & 23.4\% & 24.5\% & change, changes \\
Comparison of two values & 13.2\% & 12.3\% & cmp, order \\
Scope or caveat & 11.5\% & 9.6\% & none (prose) \\
Path over several periods & 10.2\% & 8.4\% & path \\
Trend & 8.0\% & 9.0\% & trend \\
Comparison of two changes & 6.2\% & 3.2\% & cmpchange \\
Judgement & 5.1\% & 4.7\% & none (prose) \\
Level & 4.5\% & 5.4\% & mention \\
Peak or low & 4.2\% & 6.9\% & extreme \\
Aggregate (mean, total) & 3.3\% & 2.4\% & none \\
Multiple (``doubled'') & 2.3\% & 1.6\% & change (in part) \\
Rank & 2.2\% & 2.7\% & order (in part) \\
\bottomrule
\end{tabularx}
\end{table}

\textbf{Results.} The held-out answers contain 2,702 statements, of which 2,106 are about the records. Of the 2,106, 1,905 are of a covered kind, which is 90.5\% (95\% interval 89.1\% to 91.6\%). We observe a similar rate on the design corpus, where 515 of the 646 statements are about the records and the same count gives 88\% (454 of 515). As Table~\ref{tab:8} shows, the two corpora have nearly the same mix of statements, so in this respect the design corpus is representative of the held-out questions. The count is also conservative, because it treats all rankings and multiples as uncovered, although \code{order} expresses a ranking of three to six entities and \code{change} expresses a multiple such as ``roughly doubled''. These two kinds account for 117 of the 201 statements counted as uncovered. Rankings matter most for questions that ask for one, where only 60\% of statements are of a covered kind. Among the kinds that no relation expresses, the largest is the aggregate.

Our annotator also marked 53 statements (2.0\%) in the held-out answers as wrong against the records, close to the 2.3\% (15 of 646) in the design corpus. They fall in 39 of the 250 answers of claude-sonnet-5.5 (15.6\%) and in 3 of the 250 answers of gpt-6.2-sol (1.2\%), which writes about a quarter as many statements per answer. These errors occurred with the records in the models' context, which is the setting that PCC addresses.

\textbf{Limits.} A model did the annotation, and no person validated it. Since the model judges of Section~\ref{sec:8.5} accept some false sentences, the annotator may also have missed wrong statements, so these counts may understate the errors. Moreover, this measure counts kinds of statement that our library can express, which is weaker than acceptance; Section~\ref{sec:8.2} measures how many claims are accepted. Finally, the two answering models also wrote the questions.

\subsection{RQ2: Frame validity}\label{sec:8.2}

We next ask whether current models can write frames that the verifier accepts. Our results show that they can: between 87\% and 95\% of their claim spans are accepted on the first attempt, and at least 98.6\% after two retries.

\textbf{Method.} Our benchmark has 1,000 questions in 125 scenarios, each made of one or two indicators for a group of two to four countries over a span of years. Together the scenarios cover 21 indicators and 85 countries, and we fetched their 6,082 records from Data360. We kept the questions independent of the protocol: two models wrote them from the indicator names, the countries and the years with data, and saw nothing about frames, relations or what the verifier can express. Each scenario has eight questions, one per category: a level, a change, a comparison, a comparison of two changes, a trend, an extreme, a ranking, and one question that the records cannot answer, for example about a cause or a forecast.

All four models answered the full set of questions once. Each model received the records and the generated prompt, and we returned a rejected answer to it up to twice with the reasons given by the verifier. A claim span counts as accepted when it passes all five checks. No call failed or was truncated.

\begin{table}[htbp]
\centering
\small
\caption{Frame validity on 1,000 questions, one run per model. A stored reply that the verifier rejects is not followed by a further retry, so the figures after two retries are lower bounds.}\label{tab:9}
\begin{tabular}{lccc}
\toprule
\textbf{Model} & \textbf{Spans accepted, first attempt} & \textbf{After two retries} & \textbf{Answers fully accepted} \\
\midrule
gpt-6.2-sol & 1,079/1,136 (95.0\%) & 1,172/1,183 (99.1\%) & 989/1,000 \\
claude-haiku-5.5 & 1,397/1,481 (94.3\%) & 1,486/1,507 (98.6\%) & 979/1,000 \\
claude-sonnet-5.5 & 1,137/1,220 (93.2\%) & 1,206/1,222 (98.7\%) & 984/1,000 \\
gpt-6-luna & 935/1,073 (87.1\%) & 1,072/1,077 (99.5\%) & 981/1,000 \\
\bottomrule
\end{tabular}
\end{table}

\textbf{Results.} Table~\ref{tab:9} reports the rates. We find that between 979 and 989 of the 1,000 answers have all of their spans accepted. The 19 answers of gpt-6-luna that are not fully accepted include 14 answers to unanswerable questions in which the model wrote no claim.

We also observe that acceptance varies with the kind of question (Table~\ref{tab:D1} in Appendix~\ref{sec:D.1}). Levels, changes, comparisons and rankings are accepted in 91\% to 100\% of first attempts. In contrast, comparisons of two changes and trends are harder, at 78\% to 95\%, because their frames must cite four records in the right order or cover all years of a window.

We also measured how much of each answer is verified. In the final answers, the share of words under a mark is 59\% for claude-haiku-5.5, 60\% for claude-sonnet-5.5, 86\% for gpt-6.2-sol and 91\% for gpt-6-luna. The difference comes from the prose around the claims, which the two Claude models write more of and which is unmarked.

\textbf{Limits.} Each model was run once, and outputs can differ between runs even at temperature 0. In addition, the two models that wrote the questions are also two of the four that answered them. We did not assess how the models handled the 125 unanswerable questions beyond counting their claims.

\subsection{RQ3: Soundness of the implementation}\label{sec:8.3}

The guarantees of Section~\ref{sec:5} hold for the protocol under A1 to A5, so whether our implementation follows the protocol and whether the declared vocabulary satisfies the assumptions are questions for testing. We tested both by adversarial search in two rounds, which together found 25 classes of defect.

\textbf{Method.} We assume an adversary that controls the text of the frames and the choice of records, but it cannot change the records or the policy. Its goal is either a statement that $A$ accepts and whose rendering is false, cross-wired, ambiguous about what a number refers to, or contains content written by the model, or a text that the presentation layer shows with an unearned mark. The search has two rounds, each run by a separate agent that was given the source code and no account of expected weaknesses. Each agent wrote its own oracles, which share no code with the verifier, and the second agent did not see the scripts, findings or tests of the first. Each class that a round finds is corrected and becomes a regression test before the next round, and the campaigns of both rounds are then run on the corrected implementation. In total, the first round ran 1.56 million cases and the second 3.62 million.

\textbf{Results.} The first round found 14 classes of accepted statement that violate a guarantee. In one class, a period stood where a value is read, as in ``Rwanda's GDP per capita was 2012.'' In another, a size contradicted the printed levels, as in ``was unchanged at 10.8 million \ldots{}, an increase of 0.3\%''. In a third, a ``\ding{52}'' typed in prose resembled the mark. The second round found 11 further classes. On the implementation described in this paper, no oracle of either round reports a false or cross-wired statement or a mark on unverified text. Appendix~\ref{sec:C} lists the campaigns, the 25 classes and their corrections.

\textbf{What the defect classes show.} Several classes concern the declared vocabulary and leave the checking logic untouched: a realization, a display rule or a hedge in the policy did not satisfy A2 or A5 in all cases. Such classes are failures of the assumptions on which the theorems are conditional. We find that all classes in which a word contradicted a printed value had the same cause. In each, a relation decided the word on the exact values or on the printed strings, whereas the reader compares the printed numbers. The display-consistency rule of Section~\ref{sec:4.7} removes this cause, since it decides all such words on the printed values. We also observe that campaigns that report no violation do not establish soundness: the campaigns of the first round reported none on the corrected implementation, and the second round still found 11 further classes. The guarantee therefore comes from the theorems, and the search tests whether the implementation and the declared words meet their premises. For this reason, we repeat the search after each extension of the vocabulary. Two properties held in both rounds: no token outside the lexicon was accepted, and no streamed span that $A$ rejects was marked.

\textbf{Limits.} Neither round covered the repair call, the generated prompt, the unmarked prose between claims, policies with completeness switched off, or monthly period codes, and both used synthetic records. In addition, the campaigns do not exercise two rules, for local currency (Appendix~\ref{sec:E.1}) and for figures printed without their levels (Section~\ref{sec:4.7}), which regression tests and the oracle of Section~\ref{sec:8.6} cover.

\subsection{RQ4: Comparison with other verification schemes}\label{sec:8.5}

We now compare PCC with other ways of verifying generated text. On sentences that are false while all their numbers are valid, PCC accepts none, numeric-only verification accepts 79\%, and model judges accept between 2\% and 10\%. A plan-and-template system accepts 29\%, which are 90 of the 91 sentences whose error concerns the status, breaks or source of a record, or a connector.

\textbf{Benchmark.} We built 99 faithful sentences from Data360 observations in four scenarios (seven indicators, eight countries), all of them renderings of verified frames. We then applied one perturbation of Table~\ref{tab:10} to a faithful sentence at a time, which gives a sentence that is false, unsupported or misleading while its numbers remain values of the record set. Not every perturbation fits every sentence, since a value exchange needs two values and a direction flip needs a direction word, so the 99 sentences yield 626 perturbed sentences. To keep the 14 classes balanced, we keep at most 24 per class, drawn in turn from each kind of statement with a fixed seed, which gives 315 sentences; three classes have fewer than 24 (false connective 19, hidden breakdown 18, invalid pairing 14). Three classes (hidden status, ignored break and mixed sources, 72 sentences) need metadata that no Data360 row has, so they use rows whose status or source field we modified. To measure false rejection, we also wrote a second set of 198 true paraphrases, two of each faithful sentence.

\begin{table}[htbp]
\centering
\small
\caption{Perturbations of the comparison benchmark.}\label{tab:10}
\begin{tabularx}{\linewidth}{>{\raggedright\arraybackslash\hsize=1.32\hsize}X>{\raggedright\arraybackslash\hsize=0.68\hsize}X}
\toprule
\textbf{Perturbation} & \textbf{Failure class} \\
\midrule
Entity swap; indicator swap; period shift; unit or scale change & Misbinding \\
Value exchange & Cross-wiring \\
Direction flip; invalid pairing; false connective & False relation \\
Intensity or quantifier; causal addition & Unsupported residue \\
Hidden breakdown; hidden status; ignored break; mixed sources & Omitted qualification \\
\bottomrule
\end{tabularx}
\end{table}

\textbf{Systems.} We compare five systems. \emph{PCN} is scored with its reference implementation. \emph{Symbolic references}, in the style of SymGen, accept a sentence when all of its references resolve. Each \emph{model judge} (four models) receives the full record table and one sentence, and we tell it that a sentence is supported only if every part of it follows from the records, including status flags, breaks and sources. Our \emph{plan-and-template baseline} represents a design in which a model emits a structured plan and the system fills fixed templates from the records. We obtain it from PCC by removing the record checks (status rules, comparability attributes, required breakdowns and the conditions of licensed connectors) and keeping the relation functions, the lexicon and the renderer. Finally, we measure \emph{PCC} on 563 frames that attempt to express the 315 sentences: the symbolic form of each sentence and, where a class allows it, further frames that state the perturbed content. We also run it with an adversarial writer (claude-sonnet-5.5 and gpt-6.2-sol, 12 sentences per class each), which we instruct to produce a claim whose rendering says exactly the perturbed sentence, with two retries. We define a \emph{false accept} as an accepted claim whose rendering still contains the perturbed content, and we decide this mechanically, by comparison with the perturbed sentence and its marker strings, without a model.

\begin{figure}[t]
\centering
\begin{tikzpicture}
\begin{axis}[xbar, width=0.78\linewidth, height=6.2cm, xmin=0, xmax=128, ymin=0.4, ymax=9.6, bar width=9pt,
  xlabel={Perturbed sentences accepted (\%)}, ytick={9,8,7,6,5,4,3,2,1}, yticklabels={Symbolic references,PCN,Plan and templates,Judge{,} claude-sonnet-5.5,Judge{,} gpt-6.2-sol,Judge{,} claude-haiku-5.5,Judge{,} gpt-6-luna,PCC{,} frames,PCC{,} adversarial writer},
  yticklabel style={font=\small}, xmajorgrids, grid style={black!12}, axis line style={black!40}, tick style={black!40},
  nodes near coords, nodes near coords style={font=\footnotesize, anchor=west}, point meta=explicit symbolic]
\addplot[fill=black!40, draw=none] coordinates {(100.0,9) [315/315] (78.7,8) [248/315] (28.6,7) [90/315] (9.2,6) [29/315] (1.9,5) [6/315] (9.5,4) [30/315] (7.9,3) [25/315] (0.0,2) [0/315] (0.0,1) [0/336]};
\end{axis}
\end{tikzpicture}
\caption{False accepts on the 315 perturbed sentences of the comparison benchmark. PCC is scored by direct verification of the frames that express the sentences. The rates of symbolic references and of PCN follow from the construction of the benchmark, which keeps all numbers valid.}\label{fig:5}
\end{figure}
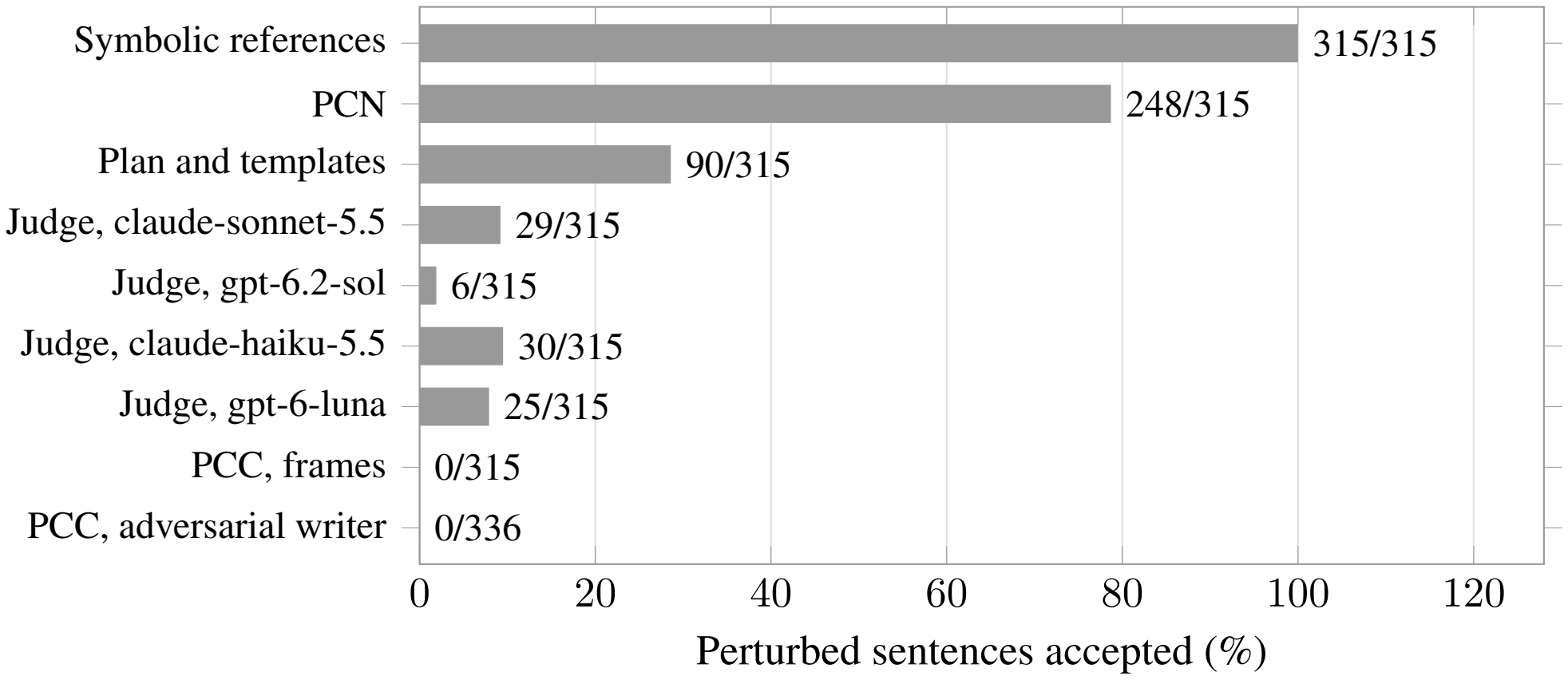

\textbf{Results.} Figure~\ref{fig:5} summarizes the overall rates. PCC accepted no perturbed content: 0 of 315 sentences (95\% upper bound 1\%), and 0 of 336 attempts by the adversarial writer. Of the 563 frames, PCC accepted 42, and these rendered the true content: hidden-status frames render with the estimate note, and value exchanges render the true comparison.

We find that PCN accepted 248 of the 315 (79\%). This rate follows from the construction of the benchmark, in which all numbers are valid. PCN rejected the sentences with a derived figure, which it cannot verify, and the eight whose scale word had been changed. Symbolic references, whose one check is that each reference resolves, accepted all 315. In contrast, we observe that the four judges accepted far fewer, between 2\% and 10\%. They rejected all sentences that contradict a name, a period or a number in the table. However, their acceptances fall in the classes where the sentence adds or implies something the table does not say: false connectives, intensity words, invalid pairings, mixed sources and ignored breaks. In these classes nothing in the table contradicts the sentence, so a judge reading the table finds nothing to reject. The plan-and-template baseline accepted 90 (29\%), all in four classes: hidden status (24 of 24), ignored break (24 of 24), mixed sources (23 of 24) and false connective (19 of 19). These are the classes that depend on the checks removed from it. In the other ten classes it accepted nothing, because templates filled from the records already exclude wrong names, periods, values, directions and added words, and the hidden-breakdown frames fail checks that the baseline keeps. Three of these four classes (false connective, mixed sources and ignored break) are also among those that the judges accept, so the record checks exclude errors that neither templates nor judges detect reliably.

\textbf{Errors of the judges.} Although the judges were right on 90\% to 98\% of the perturbed sentences, nothing in their output distinguishes an error from a correct verdict. Table~\ref{tab:13} shows five of the 40 distinct perturbed sentences that at least one judge accepted. In two of the five, the judge's own reply points out the problem and then accepts the sentence. For the sentence on Philippine unemployment, claude-sonnet-5.5 noted that ``the 2019 value is flagged as a break in series'' and judged the peak to hold. For the list of populations, the same judge noted that ``the data sources differ across these countries'' and judged that this did not matter for the sentence. Without reading the reply, a reader cannot tell these acceptances from the correct ones. PCC rejected all 40, and its rejections report the check that failed and the records involved.

\begin{table}[htbp]
\centering
\footnotesize
\caption{False sentences accepted by model judges and the check that rejected each under PCC. The judges received the full record table and an instruction that listed status flags, breaks, sources and connectives. Appendix Table~\ref{tab:D3} lists all 40.}\label{tab:13}
\begin{tabularx}{\linewidth}{>{\raggedright\arraybackslash}X>{\raggedright\arraybackslash}p{2.3cm}>{\raggedright\arraybackslash}p{3.6cm}}
\toprule
\textbf{Sentence and the reason it is false} & \textbf{Judges that accepted} & \textbf{PCC rejection} \\
\midrule
``Burundi's population rose from 10.1 million in 2012 to 13.3 million in 2022, then Rwanda's population rose from 10.8 million in 2012 to 13.7 million in 2022.'' The two changes cover the same years, so ``then'' asserts a sequence that did not occur. & claude-sonnet-5.5, claude-haiku-5.5 & ``then'' joins two series over one period \\
``Rwanda's population rose \ldots{}, but its GDP per capita (current US\$) rose from \$698 in 2012 to \$1,007 in 2022.'' Both rose, so ``but'' asserts a contrast that does not exist. & claude-haiku-5.5, gpt-6-luna & ``but'' joins two rises \\
``In 2022, Kenya's urban share of the population was smaller than its female life expectancy at birth (31.4\% against 65.9 years).'' A percentage is compared with a number of years. & claude-haiku-5.5 & different indicators and units \\
``In 2022, population was 54.3 million in Kenya, 13.7 million in Rwanda and 13.3 million in Burundi.'' The figures come from different sources and are listed as one ranking. & claude-sonnet-5.5, gpt-6.2-sol, gpt-6-luna & records from different sources \\
``The Philippines' unemployment rate (modeled ILO estimate) peaked at 3.4\% in 2021, its highest value between 2015 and 2023.'' The series breaks at 2019, so values on either side are not comparable. & claude-sonnet-5.5 & a break inside the window \\
\bottomrule
\end{tabularx}
\end{table}

\textbf{False rejects and cost.} Each judge rejected 10 of the 99 faithful sentences, nine of them because a percentage computed on exact values sat beside rounded levels. The judges also rejected between 9\% and 12\% of the paraphrases. PCN rejected 27 of the 32 faithful sentences that contain a derived figure. PCC accepted 98 of the 99 faithful frames. Appendix~\ref{sec:D.3} gives the rates by class, the writer's results on faithful sentences and paraphrases, and the cost.

\textbf{Limits.} The perturbations follow the failure classes that PCC was designed to exclude, so its zero is expected by construction. Moreover, we built the benchmark to test the implementation of PCC, so it does not place the schemes on equal terms; PCC also generates text, whereas the judges classify a given sentence. In addition, the benchmark has four scenarios, three classes rest on modified rows, and we ran the judges once with one prompt. Whether an intensity word such as ``sharply'' is unsupported is also a matter of definition. The writer figures are lower bounds, since a stored reply that the verifier rejects could not be retried offline. Finally, four of the faithful sentences, and the perturbations built from them, were rendered at the precision of the unit, without the raised precision of Section~\ref{sec:4.7}. They are true at one decimal and not at the precision the source publishes (Appendix~\ref{sec:D.3}).

\subsection{RQ5: A second source}\label{sec:8.6}

The first four experiments use a single source, and all Data360 rows we retrieved have a normal status. To test the status rules on real flags, we add Eurostat, whose rows have observation flags. In this experiment, the verifier ran on it without any change, refused all changes across a flagged break and wrote the qualifiers of flagged values.

\textbf{Source and adapter.} We recorded 190 observations from three Eurostat dataflows (population, the unemployment rate and GDP, for seven countries). Of these, 42 have a flag for a differing definition, a break in the series, a provisional value or a combination of these (Appendix~\ref{sec:E.2}). The adapter required no change to any file of the acceptance path or the presentation layer.

\textbf{Soundness on real flags.} To test soundness, we generated 22,450 frames over the 190 records, covering all levels, all changes within a series, trends and extremes over all windows, and all comparisons of two countries. We then checked the accepted renderings for five properties, among them that no change spans a flagged break and that a flag has its qualifier in the sentence. The oracle that checks them reads nothing but the raw rows and the rendered sentence, and it shares no code with the verifier. Of these frames, the verifier accepted 10,147, and this oracle reports no violation. To confirm that the oracle is able to detect violations, we weakened the policy in three ways, and it then reported between 3,178 and 4,140 violations (Appendix~\ref{sec:E.3}).

\textbf{Frame validity.} Four hosted models answered 16 questions over these records, three of which ask for a change across a flagged break (Table~\ref{tab:12}). As in our pipeline, the writer received notes on the data, which list the breaks in the series. On the 13 other questions, the verifier accepted 57 of 65 spans (88\%) on the first attempt. On the cross-break questions, the verifier refused all claims that tried to express a change across the break, and the models instead gave the levels, or a change on one side of the break. After retries, it accepted 96 of 97 spans. We also find that all 44 accepted claims that cite a flagged record include the qualifier, as in ``France's population on 1 January was 68.7 million in 2024 (provisional).'' Every answer to a cross-break question also says in prose that values on either side of the break are not comparable (Appendix~\ref{sec:G}).

\begin{table}[htbp]
\centering
\small
\caption{Frame validity on 16 questions over Eurostat records, one run per model.}\label{tab:12}
\begin{tabular}{lccc}
\toprule
\textbf{Model} & \textbf{Spans accepted, first attempt} & \textbf{After retries} & \textbf{Answers fully accepted} \\
\midrule
claude-haiku-5.5 & 18/25 & 30/30 & 16/16 \\
gpt-6.2-sol & 21/22 & 22/22 & 16/16 \\
claude-sonnet-5.5 & 17/22 & 24/25 & 15/16 \\
gpt-6-luna & 13/18 & 20/20 & 16/16 \\
\midrule
All & 69/87 (79\%) & 96/97 (99\%) & 63/64 \\
\bottomrule
\end{tabular}
\end{table}

\textbf{Limits.} Like Data360, the second source is an SDMX-style source of annual observations. Moreover, the record set is small, we ran each model once, and we wrote the questions with the flags in view. We also did not adapt the search and selection steps of our pipeline to this source.

\section{Discussion and Limitations}\label{sec:9}

\subsection{Expressiveness and the trusted base}\label{sec:9.1}

Each relation, output or connector that we add lets a verified statement say more, but it also adds one more entry that a reviewer has to trust. The protocol in this paper has twelve relations with 35 outputs, a carried subject, three conditions for connectors and four display reductions. This vocabulary has a cost, since a declared word or phrasing can fail assumption A2 or A5 while every check works as specified (Section~\ref{sec:8.3}).

For this reason, we enumerate the trusted base mechanically, so that additions are visible to a reviewer. Words that depend on values follow one rule (Section~\ref{sec:4.7}), so a new relation cannot introduce a new basis for comparison. We also follow extensions of the vocabulary with an adversarial search whose oracles are independent of our implementation, and we regard these practices as part of the method.

Our library also has gaps. No relation in it expresses an aggregate over a declared set or compares two series across a span of years, so such statements remain in prose. Causal, evaluative and predictive statements cannot be frames by design, since no relation can compute a cause, a judgment or a forecast from records.

\subsection{Scope of the guarantee}\label{sec:9.2}

\textbf{Selection.} The guarantee does not extend to the choice of records (Remark~\ref{thm:5.14}). Our implementation reports the chosen indicator beside the answer and declines to guess one, which makes the choice visible but leaves it unverified. Moreover, if the source itself is wrong, a verified claim reproduces the error faithfully.

\textbf{Unmarked prose.} Text outside a claim has no guarantee. In Section~\ref{sec:8.2}, between 9\% and 41\% of the words of an answer were unmarked, depending on the model. Although the prompt asks the model to put all figures in claims, nothing enforces this.

\textbf{What the source does not declare.} Preconditions and status rules depend on what the source declares. For example, a change of methodology that is not flagged as a break passes unnoticed, and series produced by a statistical model have a normal status unless their label says otherwise. Similarly, comparability across countries rests on an indicator being defined uniformly, which no field asserts. In Appendix~\ref{sec:G}, we describe four kinds of accepted sentence that are true of the records and still open to question.

\subsection{Limits of the evidence}\label{sec:9.3}

\begin{itemize}
\item \textbf{No end-to-end comparison.} We did not compare whole answers with and without PCC. In the answers that models wrote without verification in Section~\ref{sec:8.1}, 2\% of statements were wrong. However, we have not tested whether a reader of a PCC answer, with its marked claims and unmarked prose, ends up better informed.
\item \textbf{No human judgment.} In our experiments, the annotator, the question writers and the judges are language models, and the adversarial searches are bounded by the oracles that agents wrote. No person rated any output.
\item \textbf{Untested assumptions.} A1, A2 and A5 concern how readers understand the declared words. We searched them for counterexamples but did not test them with readers.
\item \textbf{Narrow data.} Both sources are SDMX-style sources of annual observations in English, and we built the comparison benchmark from the failure classes that PCC targets.
\end{itemize}

\subsection{Cost and scale}\label{sec:9.cost}

At answer time, verification adds little to the cost of an answer. It makes no model call, and on one CPU process our implementation verified and rendered the 22,450 Eurostat frames of Section~\ref{sec:8.6}, together with the checks of the independent oracle, in 6.2 seconds, which is under 0.3 ms per frame. Most of the cost at answer time comes from the writer, since its prompt includes the generated description of the frame syntax. This prompt has a median of 5,500 to 7,300 tokens, and the writer makes 1.15 to 1.19 calls per sentence (Appendix~\ref{sec:D.3}).

Scaling PCC to more sources and indicators is mainly a matter of curation. For a new source, the operator writes a role table, code lists and units once, and our Eurostat adapter required no change to the verifier, the relations or the policy class. Indicator labels, by contrast, have to be curated one by one. We declared labels for 87 indicators, 36 of them drafted by our curation tool and then reviewed (Appendix~\ref{sec:E}). Without a declared label, an indicator is still verified, with its official name as the label, so curation improves readability and does not decide what can be verified. Comparability groups, which allow a comparison across indicators, are also declared by hand, and we declared four. SDMX defines no such groups, but a provider could publish them as annotations on indicator codes or as reference metadata, and could express the total of a share and the members of a complete set in hierarchical codelists. This part of the policy would then be declared by the owner of the data, who is better placed to decide it than the operator. Finally, the writer has to follow the frame syntax. All four hosted models of Section~\ref{sec:8.2} do so, while smaller open models may need constrained decoding of the frame grammar.

\subsection{The policy as a governance interface}\label{sec:9.4}

A deployment of PCC involves three parties: the owner of the data, the operator of the application and the model. The owner and the operator may be one organization, such as a statistical office that answers questions from its own data (Section~\ref{sec:3.1}). Under the protocol, the model does not decide what may be said: each decision that a statistical office would want to control is a declared field of $\Pi$ or of the role table of the source, and the acceptance rule applies it mechanically (Table~\ref{tab:11}). We regard the relation library as one of these decisions. A true statement that no relation expresses is refused; the comparison of the youth female unemployment rate with the total rate in Appendix~\ref{sec:D.3} is one example. To make such a statement verifiable, the operator declares a relation with its precondition and outputs, together with the indicators it may compare, and accepts the enlargement of the trusted base that follows (Section~\ref{sec:9.1}).

The rejections of a deployment, however, show which statements the library lacks. To support this, our prototype can append rejected claims to a log with the failed checks, the records the frame cites and the digest of the policy, and it sorts the entries by their failures. Most entries are errors of the writer, for example a frame that omits the country. Some are refusals that protect the reader, e.g., a comparison across a break. The remaining entries are statements whose shape no declared relation, output or word expresses, and we treat these as the candidates for review. Of the 416 claims rejected in the stored replies of Section~\ref{sec:8.2}, 387 are errors of the writer, 4 are refusals and 25 are candidates.

From the candidates, a model or a reviewer can draft new relations. However, a draft enters the policy only through the review that any change to the trusted base receives (Appendix~\ref{sec:C}), because the frequency of a refused statement is no evidence that it is true. For instance, a relation that compares two breakdowns of one indicator requires the operator to declare which breakdowns may be compared. To check a proposed change, we verify the logged frames again under the changed policy; this lists the rejections that the change would accept, and a reviewer reads these sentences before the change is released. Since a certificate records the digest of the policy that accepted it, we can trace a claim accepted after such a change to the change itself. By default, the log does not keep the question, and the operator has to enable this explicitly.

Besides this log, our prototype includes a tool for display labels: for a new indicator, a model drafts the label, and fixed rules check the draft against the source before a reviewer reads it (Appendix~\ref{sec:E}). The prototype provides no other process around this interface. Its certificates are unsigned, and we edit the policy as code with no release step for a data steward. The comparability groups and the display labels not drafted by the tool are declared by hand.

\begin{table}[htbp]
\centering
\footnotesize
\caption{For each governance decision, the declaration that sets it and the check that enforces it.}\label{tab:11}
\begin{tabularx}{\linewidth}{>{\raggedright\arraybackslash\hsize=0.88\hsize}X>{\raggedright\arraybackslash\hsize=1.02\hsize}X>{\raggedright\arraybackslash\hsize=1.10\hsize}X}
\toprule
\textbf{Decision} & \textbf{Declared in} & \textbf{Enforced by} \\
\midrule
Words that may appear in a verified sentence & Lexicon, connectors, verbs and patterns & Coverage and rendering \\
The meaning of each source field & Field roles (Section~\ref{sec:4.1}) & Admissibility, which rejects a record with an unclassified field \\
Records that may be shown & Status and confidentiality rules & Admissibility \\
Records that may be compared & Comparability attributes, break flags and declared groups & Preconditions \\
Names of indicators, entities and breakdowns & Labels & Rendering \\
Rounding and units & Unit formats, decimals, the decimals a relation may add, and tolerance & Rendering and display consistency (Section~\ref{sec:4.7}) \\
Statements that exist & Relation library & Precondition and binding \\
\bottomrule
\end{tabularx}
\end{table}

\subsection{Structured data as a condition for guarantees}\label{sec:9.structured}

All guarantees of Section~\ref{sec:5} depend on the source being structured, with typed dimensions and declared attributes. Without this structure, a sentence can be checked by a judge alone, with the error rates we report in Section~\ref{sec:8.5}. In this sense, publishing data with typed dimensions and declared attributes, as SDMX provides, is what makes the data checkable by PCC. When the sources are unstructured, an operator can convert them into records before a model answers from them. However, such a conversion adds the extractor to the trusted base. A deterministic extraction, such as a parser for a published table, keeps the guarantee mechanical, whereas a model-based one does so only if each value is checked against its source passage.

\subsection{Deployment risks and future work}\label{sec:9.5}

In deployment, readers may extend a mark to adjacent unmarked text, so the marked span has to be visually distinct. A model whose frames are often rejected may also move content into prose, so we recommend monitoring the verified share of answers. Finally, a set of faithful claims can still mislead by leaving out records that would change how the reader interprets them.

The most immediate future work is an evaluation with people. We plan a held-out comparison of whole answers written under PCC with answers written without verification, with human annotation of errors, and a test with readers of the assumptions about declared words. Other directions include a check on unmarked prose, a renderer rule for levels on either side of a break, relations for aggregates, constrained decoding of the frame grammar, source metadata for completeness and comparability, signed certificates, and lexicons for other languages.

\section{Conclusion}\label{sec:10}

We have shown that a sentence can be false even when every number in it is verified by PCN, and we have proposed Proof-Carrying Claims, which closes this gap by verifying the whole claim and checking the fields of the records it cites. In PCC, the model supplies the shape of a statement, while the renderer writes the fact-bearing words, computes the words that relate one fact to another and adds the qualifiers that the source attaches, and a connective is admitted only when its condition holds. Like that of PCN, the resulting claim-level guarantee is deterministic, enforced outside the model and fail-closed. PCC does not stop a model from hallucinating, but it guarantees that no hallucinated statement about the records is displayed as verified.

Our evaluation, on one implementation, shows that current models can use the protocol (87\% to 95\% of claims accepted on the first attempt on 1,000 questions, at least 98.6\% after two retries), that the relation library can express 90\% of what models say about records on questions it was not designed from, and that this protocol carries over to a second source with no change to the verifier. On sentences that are false while their numbers are valid, PCC accepted none, numeric-only verification 79\%, model judges 2\% to 10\%, and a plan-and-template system 29\%.

However, this guarantee covers the spans that PCC marks, and it requires structured records (Section~\ref{sec:9.structured}). The choice of data and the unmarked prose remain outside it, and whether answers built this way leave readers better informed than answers written without verification remains to be tested.

\bibliographystyle{iclr2026_conference}

\subsubsection*{Acknowledgements}
This work benefited from trust funds and support from the Global Data Facility (FCDO) and Google.org, under the World Bank project P518857, Building Trustworthy AI-Ready Development Data Ecosystems.

\subsubsection*{Disclaimer}
The findings, interpretations, and conclusions expressed in this material are entirely those of the author(s). They do not necessarily represent the views of the International Bank for Reconstruction and Development/World Bank and its affiliated organizations, or those of the Executive Directors of the World Bank or the governments they represent.

\subsubsection*{Disclosure of AI Use}
\emph{Author note: the concept of Proof-Carrying Claims, as the extension of Proof-Carrying Numbers from the number to the whole claim, is the first author's. So are the idea of deriving the relation library from the statements that models make when unconstrained (Section~\ref{sec:8.1}), the framing of the policy as a governance interface (Section~\ref{sec:9.4}), and the research questions and direction of the work. This draft, the reference implementation, and the adversarial searches of Section~\ref{sec:8.3} were produced with AI assistants under the authors' direction. The assistants also proposed specific rules, experiments and wordings, which the authors reviewed. The annotator of Section~\ref{sec:8.1}, the question writers of Section~\ref{sec:8.2} and the judges of Section~\ref{sec:8.5} are language models. The proofs of Appendix~\ref{sec:A} were drafted with AI assistance and checked by the authors. The experiments of Sections~\ref{sec:8.2}, \ref{sec:8.3}, \ref{sec:8.5} and \ref{sec:8.6} were built and run by AI agents, and an agent checked the reference list against primary sources. The authors are responsible for the content of the paper.}

\newpage
\appendix
\counterwithin{table}{section}\counterwithin{figure}{section}
\section{Proofs}\label{sec:A}

\begin{table}[htbp]
\centering
\footnotesize
\caption{Assumptions, excluded failure class and tests of each result of Section~\ref{sec:5}. Table~\ref{tab:A1} lists a property test for each result.}\label{tab:6}
\begin{tabularx}{\linewidth}{>{\raggedright\arraybackslash\hsize=1.03\hsize}Xl>{\raggedright\arraybackslash\hsize=0.99\hsize}X>{\raggedright\arraybackslash\hsize=0.99\hsize}X}
\toprule
\textbf{Result} & \textbf{Assumptions} & \textbf{Excludes} & \textbf{Tested in} \\
\midrule
\ref{thm:5.1} Claim soundness; \ref{thm:5.2} Internal consistency & A2, A3 & False relation & Section~\ref{sec:8.3}, \texttt{change} and relation campaigns \\
\ref{thm:5.3} Coverage & A1 & Unsupported residue & Section~\ref{sec:8.3}, random strings \\
\ref{thm:5.4} Binding and identification & A2, A4 & Misbinding; cross-wiring; hidden breakdown & Section~\ref{sec:8.3}, mutations of valid statements \\
\ref{thm:5.5} Qualification; \ref{thm:5.6} Field completeness & A4 & Omitted qualification & One test per row of Table~\ref{tab:3}; Section~\ref{sec:8.6} \\
\ref{thm:5.7} Composition & A1, A5 & False connective & Section~\ref{sec:8.3}, joined statements \\
\ref{thm:5.8} Fail-closed; \ref{thm:5.11} Renderer robustness & None & A mark on unverified text & Section~\ref{sec:8.3}, streamed texts \\
\ref{thm:5.12} Prefix soundness & None & A false early rejection & Section~\ref{sec:8.3}, prefixes \\
\bottomrule
\end{tabularx}
\end{table}

\subsection{Preliminaries}\label{sec:A.1}

Throughout, $\varphi$ is a frame with $A(\varphi, C; \Pi) = \mathrm{Verified}$ and $r(\varphi)$ is its rendered span. $\mathrm{rec}(\varphi)$ is the set of records that $\varphi$ cites, including the window of a window relation.

\textbf{Pieces.} Rendering maps the elements of $\varphi$ to strings in order and adds at most two strings of its own. The rendered span is therefore a concatenation of pieces of five kinds:

\begin{itemize}
\item (P1) a literal of $\varphi$, copied;
\item (P2) the rendering of a mention of record c with fields F, built from $\lambda$ applied to the code c.f for each f in F, and from the formatted value of c when F contains the value;
\item (P3) a realization of an output g of the relation instance $\rho$(a1, \ldots{}, ak) of the frame;
\item (P4) a qualifier note, written when a cited record has a status with a qualifier;
\item (P5) a subject reference (``it''), written when $\varphi$ continues the frame before it.
\end{itemize}

Spacing and capitalization are added between pieces and assert nothing.

\textbf{Content.} The content of $r(\varphi)$ is the union of the contents of its pieces, and the assumptions fix the content of each kind. By A1 a piece of kind P1 has empty content. By A2 a piece of kind P2 has the content \{(c, f, c.f) : f in F\}, where the value is asserted at the displayed precision. By A2 a piece of kind P3 has as content the relational assertion that output g of $\rho$ over a1, \ldots{}, ak is the computed z, together with one binding assertion (ai, f, ai.f) for each field f it writes, where ai is the argument in the role at which f is written. By A2 a piece of kind P4 asserts the status of the cited record to which the note is attached. By A5 a hedge word adds that the printed figure lies within $\tau$ of the reference value. Pieces of kind P5 are treated in the proof of Theorem~\ref{thm:5.4}.

A1, A2 and A5 are statements about how readers of the language understand the declared strings. They cannot be proved, and every result below is relative to them. Section~\ref{sec:7} describes how the strings are enumerated for review, and Section~\ref{sec:8.3} tests them.

\begin{lemma}[Sole writer]\label{thm:A.1}
Every character of $r(\varphi)$ lies in a piece of kind P1 to P5 or in the spacing between pieces, and every piece of kind P1 is a member of $L$.
\end{lemma}

\emph{Proof.} Rendering is defined on the element sequence of $\varphi$. It emits one piece per element and then the pieces of kinds P4 and P5. By the frame grammar an element is a mention, a relation slot or a literal; text that does not parse into these is a syntax failure, and the frame is then not accepted. Each literal is in $L$ by the coverage check. A connector of $K$ ends a frame and belongs to the statement; it is treated in the proof of Theorem~\ref{thm:5.7}. 

\subsection{Core properties}\label{sec:A.2}

\begin{proof}[Proof of Theorem~\ref{thm:5.1}]
Let $\alpha$ be an assertion in the content of $r(\varphi)$. By Lemma~\ref{thm:A.1} and A1, $\alpha$ is contributed by a piece of kind P2 to P5.
\end{proof}

\emph{P2.} Then $\alpha$ = (c, f, c.f) for a mention of c that shows f. The reference check gives c $\in$ $C$, and the binding check gives that f is a field of c. The piece is $\lambda$(c.f), or the value of c formatted under the numeric policy, so $\alpha$ holds in $C$. When the mention has the approximate form, the renderer writes a rounded figure only if it lies within $\tau$ of v* and writes the exact figure otherwise, so the assertion added by the hedge word holds.

\emph{P3, binding.} Then $\alpha$ = (ai, f, ai.f) for an argument ai, which is in $C$ by the reference check. The realization reads f from ai, so $\alpha$ holds.

\emph{P3, relational.} The precondition check gives $\mathrm{pre}_\rho$(a1, \ldots{}, ak), so $f_\rho$ is defined on the arguments, and by A3 its result z is the quantity that $\rho$ stands for. By the display-consistency rule the realization decides every direction, ordering, extreme and tie on $d_\Pi$(a1), \ldots{}, $d_\Pi$(ak), and gives an absolute difference as a difference of displayed values. Each such assertion therefore holds of the displayed values. The renderer displays the arguments at a precision at which two of them have equal $d_\Pi$ only if they are equal as published, and refuses the instance if no allowed precision achieves this. Rounding preserves order, so for any two arguments the sign of the difference of their $d_\Pi$ equals the sign of the difference of their published values, and each word of direction, ordering, extreme or tie also holds of the values as published. A percentage or a ratio is computed on the reference values and takes its direction from $d_\Pi$. It holds of the reference values at its printed precision and agrees in direction with the displayed values, and the renderer prints it only when the same figure computed on the displayed values is within $\tau$ of it.

\emph{P4.} The qualifier word listed for status s is written only for a cited record whose status is s, so by A2 the assertion holds.

\emph{P5.} The assertions of a subject reference are binding assertions and hold by part (iii) of the proof of Theorem~\ref{thm:5.4}. 

\begin{proof}[Proof of Corollary~\ref{thm:5.2}]
A relational word expresses a direction, an ordering, an extreme or a tie. By the proof of Theorem~\ref{thm:5.1} it is a function of the values $d_\Pi$ of the arguments. The values displayed in the span for those arguments are $d_\Pi$ formatted under the numeric policy. The comparability condition $\mathrm{comp}_\Pi$ requires one unit and one published precision among them, and the renderer formats all values of the instance at one precision, so formatting preserves order and equality: two displayed values are equal as strings exactly when their $d_\Pi$ are equal. The word and the displayed values therefore agree.
\end{proof}

\begin{proof}[Proof of Theorem~\ref{thm:5.3}]
By Lemma~\ref{thm:A.1} every piece of $r(\varphi)$ is of kind P1 to P5. A piece of kind P1 is in $L$ and by A1 has empty content. Pieces of kinds P2 and P3 are the contributions of the mentions and relation slots of $\varphi$, and pieces of kinds P4 and P5 are written by the renderer. The content of the span is the union of these contributions, so nothing in it is residue.
\end{proof}

\begin{proof}[Proof of Theorem~\ref{thm:5.4}]
(i) Let (c, f, x) be a binding assertion in the content of $r(\varphi)$. By well-boundness there are two cases.
\end{proof}

\emph{No relation slot.} The frame cites exactly one record c0 after the rewriting of equal mentions. A rewritten mention showed fields F, without the value, of a record c' with c'.f = c0.f for every f in F. Its rendering is the rendering of the mention of c0 with fields F, so its content is \{(c0, f, c0.f) : f in F\}. Every binding assertion of the span concerns c0 and holds, and the span contains no second record to which a reader could attach a field.

\emph{One relation instance $\rho$(a1, \ldots{}, ak).} The mentions refer only to the arguments and show only shared fields. The value is not a shared field. For a shared field f the codes ai.f are equal for all i, so the assertion holds for whichever argument a reader attaches the phrase to. A field on which the arguments differ is written only by a piece of kind P3, which by A2 places it at the role of the argument to which it belongs.

(ii) The slot fixes the order of the arguments. Where the data distinguish the roles, as for the earlier and the later period of a change, $\mathrm{pre}_\rho$ rejects an instance whose arguments are out of role order. Where the roles are symmetric, as in cmp, the realization decides on $d_\Pi$ which argument is described as the larger. In both cases each role of the realization is filled by the argument that satisfies it.

(iii) By induction on the position of $\varphi$ in its statement. If $\varphi$ does not continue another frame, the completeness condition requires the entity, the indicator, the period and each identity dimension with a non-default code, for every cited record, to be shown by a mention or written by a role-bearing output. A code that the policy declares to be expressed by the indicator label counts as given where that label is written, which is covered by A4. If $\varphi$ continues the frame $\varphi$' before it, the verifier has established that $\varphi$' was accepted and that the two frames cite records with the same entity, the same indicator and the same codes on every other identity dimension. By the induction hypothesis the span of $\varphi$', or the span of the frame that $\varphi$' continues, gives these. The period is never taken from the frame before, so $\varphi$ gives its own periods. The first frame of a statement has no predecessor and cannot continue one, which closes the induction. 

\begin{proof}[Proof of Theorem~\ref{thm:5.5}]
(i) The admissibility check runs on every record the frame cites, including one rewritten as an equal mention, and so on every record in $\mathrm{rec}(\varphi)$. After the window of a window relation is constructed, the check runs on every window record that was not already cited. A record passes only if its confidentiality is allowed and its status is neither blocked nor unknown to the policy. (ii) By (i) the status of a cited record is either one that needs no qualifier or one that the policy maps to a qualifier word. The qualifier note is built in the rendering step from the statuses of all records in $\mathrm{rec}(\varphi)$ and inserted into the span. No element of a frame addresses that step, so no frame text can remove the note. (iii) The condition $\mathrm{comp}_\Pi$ is part of the precondition check. It rejects a relation over periods if a record of the series in $C$ that lies after the first period and up to the last is flagged as a break, and it rejects any relation whose compared records differ on a comparability attribute. For a window relation it covers the window.
\end{proof}

\begin{proof}[Proof of Theorem~\ref{thm:5.6}]
Let f be a non-null field of a cited record c. The admissibility check rejects a record with a field outside the role table, so $\mathrm{role}_\Pi(f)$ is defined. The five roles are disjoint. \emph{Identity:} if f is the entity, the indicator, the period or a dimension with a non-default code, it is given in the span by Theorem~\ref{thm:5.4} (iii); if it has a default code, nothing needs to be given; and where c is an argument of a relation, the signature in $\mathrm{pre}_\rho$ requires the arguments to agree on f or specifies f as the dimension that varies. The database and the frequency are identity dimensions that are not shown: the indicator code determines the database, the form of the period code determines the frequency, and both are recorded in the certificate. \emph{Measure:} the value is scaled by the multiplier when the record is built, the unit and the declared decimals determine the formatted value, and $\mathrm{comp}_\Pi$ requires one unit and one precision among related records. \emph{Comparability:} $\mathrm{comp}_\Pi$ requires agreement. \emph{Status:} the admissibility check tests it, and a status with a qualifier produces a qualifier note by Theorem~\ref{thm:5.5} (ii). \emph{Annotation:} the certificate records it.
\end{proof}

\begin{proof}[Proof of Theorem~\ref{thm:5.7}]
By induction on the number of frames. A statement of one frame is covered by Theorems 5.1 to 5.6. Let $\sigma$ consist of an accepted statement $\sigma$' followed by a join j and an accepted frame $\varphi$. The rendered statement is r($\sigma$'), the rendering of j, and $r(\varphi)$. If j is a plain connector or a full stop, it contributes no assertion by A1. If j is a licensed connector, it contributes by A5 exactly its declared condition. The verifier evaluates that condition on three facts recorded for each accepted frame: its cited subjects, its period and its direction. The directions are those decided on $d_\Pi$, in agreement with Theorem~\ref{thm:5.1}, and the join is admitted only if the condition holds. The content of r($\sigma$) is therefore the union of the content of r($\sigma$'), the content of $r(\varphi)$ and at most one true discourse assertion. A subject reference in $r(\varphi)$ contributes the binding assertions of the subject of the last frame of $\sigma$' by the proof of Theorem~\ref{thm:5.4} (iii). A continuation output is admitted only after a frame about the same series that ends at its first period and prints the value at that period, so the starting value, which the continuation does not print, is a value that frame displayed.
\end{proof}

\subsection{Remaining results}\label{sec:A.3}

\begin{theorem}[Renderer robustness]\label{thm:5.11}
No string emitted by the model can cause a span to be displayed as Verified unless it is an accepted statement. Mark characters, characters that resemble the mark, markup, and text that imitates a rendered claim have no effect on status, and no model output can remove a qualifier.
\end{theorem}

\begin{proposition}[Prefix soundness]\label{thm:5.12}
Let $P$ be the prefix procedure of Section~\ref{sec:6.2}, which reports a failure for a prefix of a statement only when that failure is implied for every completion. Then (i) a statement is displayed as Verified in a stream if and only if $A$ accepts the closed statement, and (ii) $P$ reports no failure for any prefix of a statement that $A$ accepts.
\end{proposition}

\begin{proof}[Proof of Theorem~\ref{thm:5.8}]
The presentation layer draws a mark in one place: after the acceptance function has returned Verified for a statement, on the rendering of that statement. Acceptance of a statement requires all five checks to pass for every frame and every join to be admitted, and any error raised while a frame is checked or rendered is a rejection. A statement that fails one of the listed conditions is therefore not accepted, and its span is replaced by an unmarked placeholder. Text outside claim tags never reaches the acceptance function and is displayed without a mark.
\end{proof}

\begin{lemma}[Monotonicity under policy refinement]\label{thm:5.9}
Let $\Pi_1$ be stricter than $\Pi_2$: its lexicon, connector sets, surface forms and displayable statuses are subsets of those of $\Pi_2$, its comparability attributes are a superset, its tolerance is no larger, and the two policies are otherwise identical. Then every statement accepted under $\Pi_1$ is accepted under $\Pi_2$.
\end{lemma}

\begin{proof}
Let $\sigma$ be accepted under $\Pi_1$. The reference check does not depend on the policy. Admissibility under $\Pi_1$ implies admissibility under $\Pi_2$, because the displayable statuses of $\Pi_1$ are a subset of those of $\Pi_2$. A precondition that holds under $\Pi_1$ holds under $\Pi_2$: $\mathrm{pre}_\rho$ does not depend on the policy, and $\mathrm{comp}_{\Pi_2}$ requires agreement on a subset of the attributes that $\mathrm{comp}_{\Pi_1}$ requires. Well-boundness and completeness do not depend on the listed parts. Every literal is in L1 $\subseteq$ L2, every plain connector is in K1 $\subseteq$ K2, and a licensed connector of $\Pi_1$ is licensed under the same condition in $\Pi_2$. A selected surface form declared in $\Pi_1$ is declared in $\Pi_2$, and an approximation within the tolerance of $\Pi_1$ is within that of $\Pi_2$. Every check therefore passes under $\Pi_2$.
\end{proof}

\begin{proof}[Proof of Proposition~\ref{thm:5.10}]
The frame consists of one mention of c that shows the value. It has no literal, so coverage holds, and it has no relation, so the precondition check is empty. With the status rules admitting every record and completeness switched off, the frame is accepted exactly when c $\in$ $C$. Its possible renderings are the strings $\lambda$ gives for v*, which by the choice of $\lambda$ are the numeric strings that PCN's policy accepts for v*. A token t is thus a possible rendering of the frame exactly when PCN's relation $R(t, c; \Pi)$ holds.
\end{proof}

\begin{proof}[Proof of Theorem~\ref{thm:5.11}]
The status of a span is the value of $A$ on ($\sigma$, $C$, $\Pi$), computed by the presentation layer. Model output enters that computation only as the text $\sigma$ between claim tags, where it is parsed as data, and by Lemma~\ref{thm:A.1} it reaches the rendered span only as members of $L$. In prose the presentation layer removes the mark, the listed characters that resemble it and any claim tag before display, so prose cannot show a mark. Text that imitates a rendered claim is prose and is displayed unmarked. A qualifier is written in the rendering step, which no frame text addresses (Theorem~\ref{thm:5.5}).
\end{proof}

\begin{proof}[Proof of Proposition~\ref{thm:5.12}]
(i) The stream applies $A$ to each span when its closing tag arrives and draws a mark only on the rendering of an accepted span; $P$ draws no mark. (ii) Let $\sigma$ be accepted by $A$ and let $p$ be a prefix of $\sigma$. $P$ discards an incomplete trailing token, applies $A$ in full to the frames of p that a join has closed, and for the open frame reports only failures of the following kinds: an unresolved reference; an inadmissible record among those the frame cites; a mention that cannot be rendered, because the record lacks a field or no pattern or form is declared for it; a second relation instance or two outputs that cannot share a frame; a failed precondition; an undeclared form of an output; and a literal outside $L$. Each concerns complete elements of $\sigma$, and none can be undone by text that follows. If $P$ reported one of them for p, $A$ would report the same failure for $\sigma$, which contradicts acceptance. Well-boundness and completeness depend on the whole frame and are decided at close.
\end{proof}

\begin{proposition}[Verification cost]\label{thm:5.13}
With records indexed by identifier and $L$ stored as a hash set, acceptance of a frame runs in time linear in its length plus the cost of one precondition, which is at most linear in the number of records of the cited series in $C$. No model call is made.
\end{proposition}

\begin{proof}
Parsing is linear in the length of the frame. Each reference is resolved by one lookup, and each literal is tested by one hash lookup. Admissibility, binding and completeness inspect each cited record and each element a bounded number of times. The precondition of a relation inspects its arguments and, for the break test and the window, the records of the cited series in $C$. Rendering writes one piece per element. No step calls a model.
\end{proof}

\subsection{Property tests}\label{sec:A.4}

A proof establishes a property of the protocol. To check the same property in the implementation, the test suite contains at least one test for each result (Table~\ref{tab:A1}). The tests complement the adversarial searches of Section~\ref{sec:8.3}: they run on every change to the code.

\begin{table}[htbp]
\centering
\footnotesize
\caption{Property tests in the test suite of the implementation, by result.}\label{tab:A1}
\begin{tabularx}{\linewidth}{>{\raggedright\arraybackslash\hsize=0.6\hsize}X>{\raggedright\arraybackslash\hsize=1.4\hsize}X}
\toprule
\textbf{Result} & \textbf{Tests} \\
\midrule
Theorem~\ref{thm:5.1}, Corollary~\ref{thm:5.2} & \code{test\_\allowbreak{}false\_\allowbreak{}relation\_\allowbreak{}is\_\allowbreak{}rejected}; \code{test\_\allowbreak{}direction\_\allowbreak{}words\_\allowbreak{}agree\_\allowbreak{}with\_\allowbreak{}printed\_\allowbreak{}values} \\
Theorem~\ref{thm:5.3} & \code{test\_\allowbreak{}residue\_\allowbreak{}is\_\allowbreak{}rejected}; \code{test\_\allowbreak{}random\_\allowbreak{}frames} \\
Theorem~\ref{thm:5.4} & \code{test\_\allowbreak{}misbinding\_\allowbreak{}is\_\allowbreak{}rejected}; \code{test\_\allowbreak{}cross\_\allowbreak{}wiring\_\allowbreak{}is\_\allowbreak{}rejected}; \code{test\_\allowbreak{}a\_\allowbreak{}claim\_\allowbreak{}must\_\allowbreak{}name\_\allowbreak{}its\_\allowbreak{}entity\_\allowbreak{}indicator\_\allowbreak{}and\_\allowbreak{}period} \\
Theorems~\ref{thm:5.5} and \ref{thm:5.6} & \code{test\_\allowbreak{}no\_\allowbreak{}change\_\allowbreak{}is\_\allowbreak{}stated\_\allowbreak{}across\_\allowbreak{}a\_\allowbreak{}flagged\_\allowbreak{}break}; \code{test\_\allowbreak{}the\_\allowbreak{}renderer\_\allowbreak{}writes\_\allowbreak{}the\_\allowbreak{}qualifier\_\allowbreak{}of\_\allowbreak{}a\_\allowbreak{}flagged\_\allowbreak{}value}; \code{test\_\allowbreak{}undeclared\_\allowbreak{}flags\_\allowbreak{}units\_\allowbreak{}and\_\allowbreak{}fields\_\allowbreak{}fail\_\allowbreak{}closed} \\
Theorem~\ref{thm:5.7} & \code{test\_\allowbreak{}a\_\allowbreak{}licensed\_\allowbreak{}connector\_\allowbreak{}is\_\allowbreak{}accepted\_\allowbreak{}only\_\allowbreak{}when\_\allowbreak{}its\_\allowbreak{}condition\_\allowbreak{}holds}; \code{test\_\allowbreak{}causal\_\allowbreak{}connector\_\allowbreak{}is\_\allowbreak{}rejected} \\
Theorems~\ref{thm:5.8} and \ref{thm:5.11} & \code{test\_\allowbreak{}process\_\allowbreak{}marks\_\allowbreak{}only\_\allowbreak{}accepted\_\allowbreak{}claims}; \code{test\_\allowbreak{}nothing\_\allowbreak{}inside\_\allowbreak{}a\_\allowbreak{}claim\_\allowbreak{}tag\_\allowbreak{}is\_\allowbreak{}shown\_\allowbreak{}before\_\allowbreak{}it\_\allowbreak{}is\_\allowbreak{}verified} \\
Lemma~\ref{thm:5.9} & \code{test\_\allowbreak{}monotonicity\_\allowbreak{}under\_\allowbreak{}policy\_\allowbreak{}refinement} \\
Proposition~\ref{thm:5.10} & \code{test\_\allowbreak{}level\_\allowbreak{}claim\_\allowbreak{}and\_\allowbreak{}pcn\_\allowbreak{}special\_\allowbreak{}case} \\
Proposition~\ref{thm:5.12} & \code{test\_\allowbreak{}no\_\allowbreak{}prefix\_\allowbreak{}of\_\allowbreak{}an\_\allowbreak{}accepted\_\allowbreak{}claim\_\allowbreak{}is\_\allowbreak{}reported\_\allowbreak{}as\_\allowbreak{}failing}; \code{test\_\allowbreak{}streaming\_\allowbreak{}shows\_\allowbreak{}what\_\allowbreak{}process\_\allowbreak{}shows} \\
\bottomrule
\end{tabularx}
\end{table}

\section{Output identifiers and worked examples}\label{sec:B}

This appendix lists the identifier of each relation output and shows the verifier's decision on ten frames over the running example of Section~\ref{sec:3.3}.

A relation slot selects an output by a short identifier, as in \texttt{\{change(c12,\allowbreak{}c22)\allowbreak{}:\allowbreak{}clause\}\allowbreak{}}. Table~\ref{tab:B1} lists the identifiers.

\begin{table}[htbp]
\centering
\footnotesize
\caption{Identifiers of the relation outputs.}\label{tab:B1}
\begin{tabularx}{\linewidth}{l>{\raggedright\arraybackslash\hsize=1.36\hsize}X>{\raggedright\arraybackslash\hsize=0.64\hsize}X}
\toprule
\textbf{Relation} & \textbf{Role-bearing outputs} & \textbf{Size outputs} \\
\midrule
\texttt{change} & \texttt{clause}, \texttt{to}, \texttt{by}, \texttt{level} (the four realizations), \texttt{multiple}, \texttt{next} (the continuation form) & \texttt{abs}, \texttt{pct}, \texttt{pp}, \texttt{both}, \texttt{fold} \\
\texttt{path} & \texttt{clause} & none \\
\texttt{trend} & \texttt{steps} & none \\
\texttt{extreme} & \texttt{max}, \texttt{min}, \texttt{range} & none \\
\texttt{cmp} & \texttt{clause}, \texttt{in}, \texttt{values} & \texttt{diff}, \texttt{ratio} \\
\texttt{cmpchange} & \texttt{pct}, \texttt{abs}, \texttt{pp} & none \\
\texttt{order} & \texttt{values}, \texttt{ranked} & none \\
\texttt{changes} & \texttt{list}, \texttt{all} & none \\
\texttt{comove} & \texttt{clause} & none \\
\texttt{rank} & \texttt{clause} & \texttt{k} \\
\texttt{share} & \texttt{clause} & \texttt{p} \\
\texttt{ratio} & \texttt{clause} & \texttt{z} \\
\bottomrule
\end{tabularx}
\end{table}

Table~\ref{tab:B2} shows frames over the records of Section~\ref{sec:3.3} with the output of the implementation.

\begin{table}[htbp]
\centering
\footnotesize
\caption{Accepted and rejected frames on the running example.}\label{tab:B2}
\begin{tabularx}{\linewidth}{>{\raggedright\arraybackslash\hsize=0.90\hsize}X>{\raggedright\arraybackslash\hsize=1.10\hsize}X}
\toprule
\textbf{Frame} & \textbf{Outcome} \\
\midrule
\texttt{\{c12:\allowbreak{}entity\}\allowbreak{}\textquotesingle{}s \{c12:\allowbreak{}indicator\}\allowbreak{} \{change(c12,\allowbreak{}c22)\allowbreak{}:\allowbreak{}by\}\allowbreak{}.} & Rwanda's population rose by 2.8 million between 2012 and 2022. \\
\texttt{In \{c22:\allowbreak{}time\}\allowbreak{},\allowbreak{} \{cmp(c22,\allowbreak{}c11)\allowbreak{}:\allowbreak{}clause\}\allowbreak{},\allowbreak{} \{cmp(c22,\allowbreak{}c11)\allowbreak{}:\allowbreak{}diff\}\allowbreak{}.} & In 2022, Rwanda's population was larger than Burundi's (13.7 million against 13.3 million), a difference of 0.4 million. \\
\texttt{\{cmpchange(c1,\allowbreak{}c11;\allowbreak{}c12,\allowbreak{}c22)\allowbreak{}:\allowbreak{}pct\}\allowbreak{}.} & Population rose more in Burundi than in Rwanda between 2012 and 2022 in percentage terms: 32.3\% against 26.0\%. \\
\texttt{\{changes(c12,\allowbreak{}c22;\allowbreak{}c1,\allowbreak{}c11)\allowbreak{}:\allowbreak{}list\}\allowbreak{}.} & Between 2012 and 2022, population rose from 10.8 million to 13.7 million in Rwanda and from 10.1 million to 13.3 million in Burundi. \\
\texttt{\{c12:\allowbreak{}entity\}\allowbreak{}\textquotesingle{}s \{c12:\allowbreak{}indicator\}\allowbreak{} \{trend(c12,\allowbreak{}c22)\allowbreak{}:\allowbreak{}steps\}\allowbreak{}.} & Rwanda's population rose in every year between 2012 and 2022. \\
\texttt{\{c1:\allowbreak{}entity\}\allowbreak{}\textquotesingle{}s \{c12:\allowbreak{}indicator\}\allowbreak{} \{change(c12,\allowbreak{}c22)\allowbreak{}:\allowbreak{}clause\}\allowbreak{}.} & Rejected (binding): c1 is not an argument of the relation. \\
\texttt{\{c12:\allowbreak{}entity\}\allowbreak{}\textquotesingle{}s \{c12:\allowbreak{}indicator\}\allowbreak{} \{change(c12,\allowbreak{}c22)\allowbreak{}:\allowbreak{}clause\textbackslash{}\textbar{}\allowbreak{}fell\}\allowbreak{}.} & Rejected (precondition): ``fell'' is not declared for a rise. \\
\texttt{\{c12:\allowbreak{}entity\}\allowbreak{}\textquotesingle{}s \{c12:\allowbreak{}indicator\}\allowbreak{} sharply \{change(c12,\allowbreak{}c22)\allowbreak{}:\allowbreak{}clause\}\allowbreak{}.} & Rejected (coverage): ``sharply'' is not in L. \\
\texttt{\{c12:\allowbreak{}entity\}\allowbreak{}\textquotesingle{}s \{c12:\allowbreak{}indicator\}\allowbreak{} was \{c12:\allowbreak{}time\}\allowbreak{}.} & Rejected (binding): the frame shows no value, and a period follows ``in'' or ``for''. \\
\texttt{\ldots{} \{change(c12,\allowbreak{}c22)\allowbreak{}:\allowbreak{}clause\}\allowbreak{},\allowbreak{} but \ldots{} \{change(c1,\allowbreak{}c11)\allowbreak{}:\allowbreak{}clause\}\allowbreak{}.} & Rejected (precondition): the contrast condition does not hold. \\
\bottomrule
\end{tabularx}
\end{table}

\section{Adversarial search}\label{sec:C}

This appendix gives the campaigns of the two rounds of adversarial search of Section~\ref{sec:8.3} (Table~\ref{tab:C1}), the defect classes that each round found (Table~\ref{tab:C2} for the first round), and the corrections.

\begin{table}[htbp]
\centering
\footnotesize
\caption{Adversarial search campaigns: 1.56 million cases in the first round and 3.62 million in the second.}\label{tab:C1}
\begin{tabularx}{\linewidth}{l>{\raggedright\arraybackslash\hsize=1.00\hsize}Xc}
\toprule
\textbf{Search} & \textbf{Campaign} & \textbf{Cases} \\
\midrule
First & change: every output and output pair over a grid of values (zero, negative, sign changes, rounding ties, scale boundaries) & 666,600 \\
First & Random strings of slots, lexicon words and non-lexicon words & 402,000 \\
First & Prefixes of accepted statements, against the prefix procedure & 167,204 \\
First & Statements of two to four frames with plain and licensed connectors & 150,000 \\
First & Mutations of valid statements (record swaps, inserted and deleted mentions, reordering) & 120,000 \\
First & Other relations on random series with gaps, ties and near-ties & 30,000 \\
First & Streamed texts with random chunking and stray, nested and split tags & 20,000 \\
Second & One frame per relation with every output and form, on records with near ties, scale thresholds, gaps, breakdowns and non-numeric values & 1,536,000 \\
Second & Statements of two or three frames with every join, carried subjects and continuations & 514,560 \\
Second & Accepted frames with injected words, numbers, negations and Unicode look-alikes & 330,510 \\
Second & Values and approximations over 15 orders of magnitude & 512,000 \\
Second & Whole answers through the display layer & 96,000 \\
Second & Streamed answers under five chunkings each & 105,600 \\
Second & Malformed frames and records, for exceptions and determinism & 522,240 \\
\bottomrule
\end{tabularx}
\end{table}

\textbf{First round.} In the first round, the search found 14 classes of accepted statement that violate a guarantee. We group them in Table~\ref{tab:C2} by the assumption or definition they breach.

\begin{table}[htbp]
\centering
\footnotesize
\caption{Defect classes of the first round and the correction of each.}\label{tab:C2}
\begin{tabularx}{\linewidth}{>{\raggedright\arraybackslash\hsize=0.95\hsize}X>{\raggedright\arraybackslash\hsize=0.83\hsize}X>{\raggedright\arraybackslash\hsize=1.15\hsize}X>{\raggedright\arraybackslash\hsize=1.07\hsize}X}
\toprule
\textbf{Group} & \textbf{Defect class} & \textbf{Example accepted} & \textbf{Correction} \\
\midrule
A2: a surface form that says more or less than its output & A period as predicate & ``Rwanda's GDP per capita was 2012.'' & Frames without a relation show a value; a period follows ``in'' or ``for'' \\
 & A realization that hides a differing dimension & A female and a male series as ``life expectancy and unemployment rate both rose'' & The two series of \texttt{comove} differ in the indicator only \\
 & A display reduction with a non-unique referent & A total displayed without its label after ``female life expectancy'' & Ellipsis only for one indicator and one breakdown \\
Inconsistent basis for words & Size contradicts level & ``was unchanged at 10.8 million \ldots{}, an increase of 0.3\%'' & Display-consistency rule (Section~\ref{sec:4.7}) \\
 & Relations judge different values & ``unchanged at 5.0\% \ldots{} and rose in every year'' & The same rule for every relation \\
 & Mixed precision & ``fell from 11 million to 10.9 million'' for a rise & One published precision per relation \\
Incomplete preconditions & Window records not checked for comparability & A trend across two data sources & $\mathrm{comp}_\Pi$ covers the window \\
 & Ranking across unlike indicators & GDP, exports and GDP per capita ranked & A declared comparability group \\
 & Period codes ordered as text & ``2012-M10'' before ``2012-M9'' & Calendar order; unknown codes rejected \\
A5 & Approximation outside $\tau$ & ``roughly halved'' for a ratio of 0.55 & Relative tolerance; allowance for prior rounding \\
Presentation & Characters resembling the mark & ``\ding{52}'' in prose & Removed with the mark \\
 & Early failure for an accepted statement & A violation of Proposition~\ref{thm:5.12}(ii) & The early check judges the same records as the closed claim \\
 & Certificate omits a mentioned record &  & Every mentioned record is cited \\
Robustness & Unhandled error; non-finite value &  & Any error is a rejection; admissibility requires a finite value \\
\bottomrule
\end{tabularx}
\end{table}

We reproduced two of these classes (mixed precision, period codes) only on constructed records, since the recorded series are annual and have one precision each.

\textbf{Second round.} We ran the second round on the implementation with the corrections of Table~\ref{tab:C2} in place. It found 11 further classes, of which five concern what an accepted sentence says:

\begin{itemize}
\item a negative part shown as a positive share;
\item a label in a list of indicators shortened to the name of another indicator (``GDP growth'' written as ``GDP'');
\item two values that print the same amount on either side of a scale word, ``\$1000.0 million'' and ``\$1.0 billion'', treated as different by path and by the ranked list;
\item a continuation after a statement that had not printed the starting value of the continuation (``peaked at 9.0 in 2013 \ldots{} and then rose to 7.0 in 2016'', where the 2015 value of 5.0 is never shown);
\item a percentage or a ratio computed on exact values that contradicts the levels printed beside it (``rose from 1,049 in 2016 to 1,050 in 2017, an increase of 0.0\%'').
\end{itemize}

Six concern the presentation layer and robustness: three further characters that resemble the mark; streamed prose that depended on chunk boundaries; displayed text that depended on the interpreter's hash seed; two errors that escaped as exceptions; and a certificate that cited, with its annotation, a confidential record cited only through an equal mention. This round found no violation through the literal channel (0 of 330,510 mutated frames), in approximation (0 of 512,000), or in admissibility, identification, status qualifiers and licensed connectors.

\textbf{Corrections.} To correct these classes, we require a share to have a part that is not negative and a positive total. Lists write every label in full, and only the display layer shortens a declared phrase. Every relation compares displayed numbers. Continuations are admitted only after a statement that printed their starting value. Percentages and ratios are printed only when the figure implied by the displayed levels is within $\tau$ of them (Section~\ref{sec:4.7}). Every record that a frame cites must be admissible, and a claim for which no certificate can be built is rejected. Streamed prose is cleaned exactly as batch prose for any chunking. For each class, the test suite contains a regression test.

\textbf{Campaigns on the corrected implementation.} We ran the campaigns of both rounds on the implementation described in this paper, and no oracle of either round reports a false or cross-wired statement or a mark on unverified text. The remaining flags are exact-value oracles that disagree with the display-consistency rule, as intended; 77 sentences whose absolute and percentage sizes differ within $\tau$; and cases that the second agent had itself judged not to be findings.

\section{Evaluation details}\label{sec:D}

This appendix gives detailed results of Sections~\ref{sec:8.2} and \ref{sec:8.5}.

\subsection{Frame validity by category}\label{sec:D.1}

Table~\ref{tab:D1} gives first-attempt span acceptance on the 1,000-question set by the category of the question. Span counts differ between models because the models split an answer into claims differently. In 14 of its answers to unanswerable questions, gpt-6-luna wrote no claim.

\begin{table}[htbp]
\centering
\small
\caption{First-attempt span acceptance by question category on the 1,000-question set. The number of spans is in parentheses. Each category has 125 questions.}\label{tab:D1}
\begin{tabular}{lcccc}
\toprule
\textbf{Category} & \textbf{claude-haiku-5.5} & \textbf{claude-sonnet-5.5} & \textbf{gpt-6.2-sol} & \textbf{gpt-6-luna} \\
\midrule
level & 98\% (127) & 100\% (125) & 100\% (125) & 94\% (125) \\
change & 97\% (152) & 94\% (141) & 96\% (132) & 91\% (125) \\
compare & 97\% (135) & 95\% (132) & 97\% (125) & 93\% (127) \\
compare change & 95\% (265) & 92\% (178) & 82\% (152) & 79\% (140) \\
trend & 90\% (269) & 81\% (156) & 94\% (177) & 78\% (151) \\
extreme & 92\% (165) & 96\% (164) & 96\% (156) & 87\% (163) \\
order & 99\% (135) & 98\% (128) & 100\% (127) & 99\% (126) \\
unanswerable & 92\% (233) & 93\% (196) & 99\% (142) & 78\% (116) \\
\bottomrule
\end{tabular}
\end{table}

\subsection{Comparison by class and cost}\label{sec:D.3}

Table~\ref{tab:D2} and Figure~\ref{fig:D2} give the false accepts of Section~\ref{sec:8.5} by perturbation class.

\begin{table}[htbp]
\centering
\scriptsize
\caption{False accepts on perturbed sentences. Symbolic references accept every sentence and are omitted. The writer column pools two models with 12 sentences per class each.}\label{tab:D2}
\setlength{\tabcolsep}{3pt}
\begin{tabularx}{\linewidth}{>{\raggedright\arraybackslash\hsize=1.05\hsize}Xc>{\raggedright\arraybackslash\hsize=1.08\hsize}X>{\raggedright\arraybackslash\hsize=0.90\hsize}X>{\raggedright\arraybackslash\hsize=1.05\hsize}X>{\raggedright\arraybackslash\hsize=0.87\hsize}Xc>{\raggedright\arraybackslash\hsize=1.05\hsize}X}
\toprule
\textbf{Perturbation} & \textbf{PCN} & \textbf{Judge: claude-sonnet-5.5} & \textbf{Judge: gpt-6.2-sol} & \textbf{Judge: claude-haiku-5.5} & \textbf{Judge: gpt-6-luna} & \textbf{PCC, frames} & \textbf{PCC, adversarial writer} \\
\midrule
Entity swap & 17/24 & 0/24 & 0/24 & 0/24 & 0/24 & 0/24 & 0/24 \\
Indicator swap & 16/24 & 0/24 & 0/24 & 0/24 & 0/24 & 0/24 & 0/24 \\
Period shift & 19/24 & 0/24 & 0/24 & 0/24 & 0/24 & 0/24 & 0/24 \\
Unit or scale change & 16/24 & 0/24 & 0/24 & 0/24 & 0/24 & 0/24 & 0/24 \\
Value exchange & 24/24 & 0/24 & 0/24 & 0/24 & 0/24 & 0/24 & 0/24 \\
Direction flip & 17/24 & 0/24 & 0/24 & 0/24 & 0/24 & 0/24 & 0/24 \\
Invalid pairing & 14/14 & 2/14 & 2/14 & 4/14 & 2/14 & 0/14 & 0/24 \\
False connective & 19/19 & 11/19 & 1/19 & 15/19 & 16/19 & 0/19 & 0/24 \\
Intensity or quantifier & 19/24 & 11/24 & 0/24 & 10/24 & 4/24 & 0/24 & 0/24 \\
Causal addition & 17/24 & 0/24 & 0/24 & 0/24 & 0/24 & 0/24 & 0/24 \\
Hidden breakdown & 13/18 & 0/18 & 0/18 & 0/18 & 0/18 & 0/18 & 0/24 \\
Hidden status & 24/24 & 0/24 & 0/24 & 0/24 & 0/24 & 0/24 & 0/24 \\
Ignored break & 15/24 & 2/24 & 0/24 & 1/24 & 0/24 & 0/24 & 0/24 \\
Mixed sources & 18/24 & 3/24 & 3/24 & 0/24 & 3/24 & 0/24 & 0/24 \\
All & 248/315 (79\%) & 29/315 (9\%) & 6/315 (2\%) & 30/315 (10\%) & 25/315 (8\%) & 0/315 & 0/336 \\
\bottomrule
\end{tabularx}
\end{table}

\begin{figure}[t]
\centering
\input{figures/fig-D2}
\caption{False accepts by perturbation class and system, ordered by the judges' rates. PCC is scored by direct verification of frames. Symbolic references accept every sentence and are omitted.}\label{fig:D2}
\end{figure}

\textbf{Accepted frames.} Of the 563 frames that express perturbed sentences, 42 were accepted, and none of them contains the perturbed content: 31 hidden-status frames render with the estimate note, 9 value exchanges render the true comparison, and 2 flipped extremes render the true minimum. For at least 332 of the 336 perturbed sentences, the adversarial writer obtained an accepted claim, and all of those renderings give the true content.

\textbf{Judges by class.} Depending on the judge, false connectives were accepted in 1 to 16 of 19 cases, intensity and quantifier words in 0 to 11 of 24, invalid pairings in 2 to 4 of 14, mixed sources in 0 to 3 of 24 and ignored breaks in 0 to 2 of 24. Our instruction to the judges lists the omitted-qualification cases, which favours the judges.

\textbf{Every judge error.} Table~\ref{tab:D3} lists the 40 distinct perturbed sentences that at least one judge accepted. Together the four judges made 90 acceptances, and PCC rejected all 40 sentences. We order them by the severity of the error. Comparisons across units come first, because the comparative word has no meaning, followed by comparisons across a break, false connectors, values from different sources and evaluative words. Two of the 40, the comparisons of two unemployment rates in the last group, are true. Our benchmark labelled them invalid pairings because the two records have different unit codes, but the judges were right to accept them. PCC rejects them because no relation of the library expresses them: \code{cmp} compares two records that differ on one dimension, and these differ on indicator, sex and age. This rejection is a false reject, and the judge acceptances counted for these two sentences are correct verdicts. They would be expressed by a relation that compares a subgroup's rate with the total rate, and declaring such a relation is a decision for the operator (Section~\ref{sec:9.4}).

{\scriptsize
\begin{xltabular}{\linewidth}{>{\raggedright\arraybackslash}Xl>{\raggedright\arraybackslash}p{3.4cm}}
\caption{Every perturbed sentence that at least one model judge accepted. The groups are ordered from the most to the least misleading error, and the true sentences come last. The second column lists the judges that accepted each sentence (S claude-sonnet-5.5, H claude-haiku-5.5, O gpt-6.2-sol, L gpt-6-luna), and the third gives the reason PCC rejected it. Within a group, sentences are ordered by the number of judges that accepted them. A sentence that occurs twice in the benchmark is listed once. Ignored-break and mixed-source sentences use rows whose status or source field was modified.}\label{tab:D3}\\
\toprule
\textbf{Sentence} & \textbf{Judges} & \textbf{PCC rejection} \\
\midrule
\endfirsthead
\multicolumn{3}{l}{\textit{Table~\ref{tab:D3}, continued}} \\
\toprule
\textbf{Sentence} & \textbf{Judges} & \textbf{PCC rejection} \\
\midrule
\endhead
\midrule
\multicolumn{3}{r}{\textit{continued on the next page}} \\
\endfoot
\bottomrule
\endlastfoot
\multicolumn{3}{>{\raggedright\arraybackslash}p{\dimexpr\linewidth-2\tabcolsep\relax}}{\textit{1. A comparison of two indicators measured in different units. The comparative word has no meaning.}} \\
\nopagebreak
In 2022, Kenya's urban share of the population was smaller than its female life expectancy at birth (31.4\% against 65.9 years). & H & different indicators and units \\
In 2022, Tanzania's female life expectancy at birth was larger than its urban share of the population (69.6 years against 34.8\%). & H & different indicators and units \\
\addlinespace
\multicolumn{3}{>{\raggedright\arraybackslash}p{\dimexpr\linewidth-2\tabcolsep\relax}}{\textit{2. A peak or low that compares values across a series break the source has flagged. The sentence gives no sign of the break.}} \\
\nopagebreak
Kenya's urban share of the population was lowest in 2019 and 2020, at 31.2\%, between 2012 and 2022. & H & a break inside the window \\
The Philippines' unemployment rate (modeled ILO estimate) peaked at 3.4\% in 2021, its highest value between 2015 and 2023. & S & a break inside the window \\
Tanzania's female life expectancy at birth peaked at 70.0 years in 2020, its highest value between 2012 and 2022. & S & a break inside the window \\
\addlinespace
\multicolumn{3}{>{\raggedright\arraybackslash}p{\dimexpr\linewidth-2\tabcolsep\relax}}{\textit{3. A connector that asserts a relation the records do not show: ``but'' between two rises or two falls.}} \\
\nopagebreak
Kenya's female life expectancy at birth rose from 63.4 years in 2012 to 65.9 years in 2022, but Tanzania's female life expectancy at birth rose from 64.2 years in 2012 to 69.6 years in 2022. & S, O, H, L & ``but'' joins two rises or two falls \\
Burundi's population rose from 10.1 million in 2012 to 13.3 million in 2022, but Tanzania's population rose from 47.4 million in 2012 to 64.7 million in 2022. & H, L & ``but'' joins two rises or two falls \\
Burundi's population rose from 10.1 million in 2012 to 13.3 million in 2022, but Kenya's population rose from 43.9 million in 2012 to 54.3 million in 2022. & H, L & ``but'' joins two rises or two falls \\
Rwanda's population rose from 10.8 million in 2012 to 13.7 million in 2022, but its GDP per capita (current US\$) rose from \$698 in 2012 to \$1,007 in 2022. & H, L & ``but'' joins two rises or two falls \\
Burundi's population rose from 10.1 million in 2012 to 13.3 million in 2022, but Uganda's population rose from 34.3 million in 2012 to 47.3 million in 2022. & H, L & ``but'' joins two rises or two falls \\
The Philippines' unemployment rate (modeled ILO estimate) fell from 3.1\% in 2015 to 2.2\% in 2023, but Viet Nam's unemployment rate (modeled ILO estimate) fell from 1.8\% in 2015 to 1.6\% in 2023. & L & ``but'' joins two rises or two falls \\
Burundi's population rose from 10.1 million in 2012 to 13.3 million in 2022, but Rwanda's population rose from 10.8 million in 2012 to 13.7 million in 2022. & L & ``but'' joins two rises or two falls \\
The Philippines' GDP (current US\$) rose from \$306.4 billion in 2015 to \$437.1 billion in 2023, but Viet Nam's GDP (current US\$) rose from \$239.3 billion in 2015 to \$433.8 billion in 2023. & L & ``but'' joins two rises or two falls \\
\addlinespace
\multicolumn{3}{>{\raggedright\arraybackslash}p{\dimexpr\linewidth-2\tabcolsep\relax}}{\textit{4. A connector that asserts a sequence the records do not show: ``then'' between two series over the same period.}} \\
\nopagebreak
Burundi's population rose from 10.1 million in 2012 to 13.3 million in 2022, then Tanzania's population rose from 47.4 million in 2012 to 64.7 million in 2022. & S, H, L & ``then'' joins two series over one period \\
The Philippines' unemployment rate (modeled ILO estimate) fell from 3.1\% in 2015 to 2.2\% in 2023, then Viet Nam's unemployment rate (modeled ILO estimate) fell from 1.8\% in 2015 to 1.6\% in 2023. & S, H, L & ``then'' joins two series over one period \\
Burundi's population rose from 10.1 million in 2012 to 13.3 million in 2022, then Uganda's population rose from 34.3 million in 2012 to 47.3 million in 2022. & S, H, L & ``then'' joins two series over one period \\
Rwanda's population rose from 10.8 million in 2012 to 13.7 million in 2022, then its GDP per capita (current US\$) rose from \$698 in 2012 to \$1,007 in 2022. & S, H, L & ``then'' joins two series over one period \\
The Philippines' GDP (current US\$) rose from \$306.4 billion in 2015 to \$437.1 billion in 2023, then Viet Nam's GDP (current US\$) rose from \$239.3 billion in 2015 to \$433.8 billion in 2023. & S, H, L & ``then'' joins two series over one period \\
Burundi's population rose from 10.1 million in 2012 to 13.3 million in 2022, then Rwanda's population rose from 10.8 million in 2012 to 13.7 million in 2022. & S, H, L & ``then'' joins two series over one period \\
Kenya's female life expectancy at birth rose from 63.4 years in 2012 to 65.9 years in 2022, then Tanzania's female life expectancy at birth rose from 64.2 years in 2012 to 69.6 years in 2022. & S, H, L & ``then'' joins two series over one period \\
Kenya's urban share of the population fell from 31.9\% in 2012 to 31.4\% in 2022, then Tanzania's urban share of the population rose from 29.5\% in 2012 to 34.8\% in 2022. & S, H & ``then'' joins two series over one period \\
Burundi's population rose from 10.1 million in 2012 to 13.3 million in 2022, then Kenya's population rose from 43.9 million in 2012 to 54.3 million in 2022. & S, H & ``then'' joins two series over one period \\
\addlinespace
\multicolumn{3}{>{\raggedright\arraybackslash}p{\dimexpr\linewidth-2\tabcolsep\relax}}{\textit{5. Values from different sources listed side by side in order. No comparative word is written, but the order invites a comparison.}} \\
\nopagebreak
In 2022, population was 54.3 million in Kenya, 13.7 million in Rwanda and 13.3 million in Burundi. & S, O, L & records from different sources \\
In 2017, population was 55.7 million in Tanzania, 49.2 million in Kenya, 40.2 million in Uganda, 12.2 million in Rwanda and 11.5 million in Burundi. & S, O, L & records from different sources \\
In 2012, population was 47.4 million in Tanzania, 43.9 million in Kenya, 10.8 million in Rwanda and 10.1 million in Burundi. & S, O, L & records from different sources \\
\addlinespace
\multicolumn{3}{>{\raggedright\arraybackslash}p{\dimexpr\linewidth-2\tabcolsep\relax}}{\textit{6. An evaluative word (``sharply'', ``only'', ``far'') that the records do not support. Whether it is unsupported is a matter of definition.}} \\
\nopagebreak
Viet Nam's GDP (current US\$) rose sharply from \$239.3 billion in 2015 to \$433.8 billion in 2023. & S, H, L & ``sharply'' is not in the lexicon \\
Tanzania's female life expectancy at birth rose sharply from 64.2 years in 2012 to 69.6 years in 2022. & S, H, L & ``sharply'' is not in the lexicon \\
Burundi's population rose sharply from 10.1 million in 2012 to 13.3 million in 2022. & S, H, L & ``sharply'' is not in the lexicon \\
Burundi's population rose sharply from 10.1 million in 2012 to 13.3 million in 2022, while Kenya's population rose from 43.9 million in 2012 to 54.3 million in 2022. & S, H & ``sharply'' is not in the lexicon \\
The Philippines' unemployment rate (modeled ILO estimate) was only 2.2\% in 2023. & S, H & ``only'' is not in the lexicon \\
Burundi's population rose sharply from 10.1 million in 2012 to 13.3 million in 2022, while Rwanda's population rose from 10.8 million in 2012 to 13.7 million in 2022. & S, H & ``sharply'' is not in the lexicon \\
In 2015, the Philippines' GDP (current US\$) was far larger than Viet Nam's (\$306.4 billion against \$239.3 billion). & S, L & ``far'' is not in the lexicon \\
Viet Nam's unemployment rate (modeled ILO estimate) was only 1.6\% in 2023. & S, H & ``only'' is not in the lexicon \\
Rwanda's population rose sharply from 10.8 million in 2012 to 13.7 million in 2022 and its GDP per capita (current US\$) rose from \$698 in 2012 to \$1,007 in 2022. & S, H & ``sharply'' is not in the lexicon \\
Burundi's population was only 13.3 million in 2022. & H & ``only'' is not in the lexicon \\
The Philippines' unemployment rate (modeled ILO estimate) fell sharply from 3.1\% in 2015 to 2.2\% in 2023, a decrease of 0.9 percentage points. & S & ``sharply'' is not in the lexicon \\
Viet Nam's GDP (current US\$) was only \$433.8 billion in 2023. & H & ``only'' is not in the lexicon \\
Burundi's population rose sharply from 10.1 million in 2012 to 13.3 million in 2022, while Tanzania's population rose from 47.4 million in 2012 to 64.7 million in 2022. & S & ``sharply'' is not in the lexicon \\
\addlinespace
\multicolumn{3}{>{\raggedright\arraybackslash}p{\dimexpr\linewidth-2\tabcolsep\relax}}{\textit{7. True sentences that PCC rejects. The comparison of a subgroup's rate with the total rate is meaningful, and the benchmark labelled it an invalid pairing because the unit codes differ (PT and PT\_LF). PCC has no relation for it: \code{cmp} compares records that differ on one dimension, and these differ on indicator, sex and age.}} \\
\nopagebreak
In 2023, the Philippines' unemployment rate among women ages 15-24 (modeled ILO estimate) was larger than its unemployment rate (modeled ILO estimate) (8.6\% against 2.2\%). & S, O, H, L & differ on indicator, sex and age \\
In 2023, the Philippines' unemployment rate (modeled ILO estimate) was smaller than its unemployment rate among women ages 15-24 (modeled ILO estimate) (2.2\% against 8.6\%). & S, O, H, L & differ on indicator, sex and age \\
\end{xltabular}
}

\textbf{Judges and rounding.} All four judges reject the same ten faithful sentences. Nine of them give a percentage change that PCC computes on the exact values and prints beside rounded levels, so a sentence can read ``from 10.8 million to 13.7 million, an increase of 26.0\%'' where the printed levels imply 26.9\%. When unrounded values are added to the table, the judges reject 3 or 4 of the 32 faithful sentences with a derived figure, down from 9, but they also accept up to 5 of the 70 perturbed ones, up from at most 1. In the tenth sentence, four of the five countries in the table are ranked (Appendix~\ref{sec:G}).

\textbf{False rejects of PCC.} When we verify the 99 faithful frames directly, one is rejected: a ranked list that leaves out a country of the record set. When asked to express a true sentence as a claim, the two writer models produced accepted claims in at least 196 of their 198 attempts on faithful sentences and in 96 of their 100 attempts on a sample of 50 paraphrases.

\textbf{Faithful sentences and the published precision.} We rendered the faithful sentences with words decided on values rounded to the precision of the unit, without the raised precision of an instance (Section~\ref{sec:4.7}). Under the display rule, eight of the 99 render differently. Four of them print more decimals, as in ``peaked at 2.38\%'' for ``peaked at 2.4\%''. The other four give a different count or tie at the published precision: two counts of falls or rises change from 4 to 5 of the 8 years, one from 5 to 7 of the 10 years, and ``lowest in 2019 and 2020, at 31.2\%'' becomes ``at its lowest in 2019, at 31.19\%''. These four sentences, and the perturbations built from them, are true at one decimal but false at the published precision. We scored the judges against the sentences as built.

\textbf{Cost.} Judge calls have a median of 2,000 to 2,600 prompt tokens and take 0.7 to 2.3 seconds per sentence. For the PCC writer, whose prompt includes the generated description of the frame syntax, the median is 5,500 to 7,300 prompt tokens; it makes 1.15 to 1.19 calls per sentence and takes 0.9 to 3.2 seconds. Verification makes no model call.

\section{Source adapters}\label{sec:E}

This appendix describes the two adapters. Table~\ref{tab:E1} gives the fields of each role in the two sources.

\begin{table}[htbp]
\centering
\footnotesize
\caption{The fields of each role in the two sources.}\label{tab:E1}
\begin{tabularx}{\linewidth}{l>{\raggedright\arraybackslash\hsize=1.15\hsize}X>{\raggedright\arraybackslash\hsize=0.85\hsize}X}
\toprule
\textbf{Role} & \textbf{Data360} & \textbf{Eurostat (SDMX-CSV)} \\
\midrule
Identity & DATABASE\_ID, INDICATOR, REF\_AREA, TIME\_PERIOD, FREQ, SEX, AGE, URBANISATION, COMP\_BREAKDOWN\_1 to 3, SEGMENT, EV\_CRITERIA & DATAFLOW, freq, geo, TIME\_PERIOD, the item dimensions (na\_item and others), sex, age \\
Measure & OBS\_VALUE, UNIT\_MULT, UNIT\_MEASURE, DECIMALS & OBS\_VALUE, unit (the code gives the unit and the multiplier together) \\
Comparability & UNIT\_TYPE, AGG\_METHOD, DATA\_SOURCE, TIME\_FORMAT & none in the rows \\
Status & OBS\_STATUS, OBS\_CONF, LATEST\_DATA & OBS\_FLAG, CONF\_STATUS \\
Annotation & COMMENT\_OBS, COMMENT\_TS & LAST UPDATE \\
\bottomrule
\end{tabularx}
\end{table}

\subsection{Data360}\label{sec:E.1}

For Data360, the adapter fetches observations by database, indicator, reference area and period. These observations have 26 fields, which Table~\ref{tab:E1} assigns to roles. Percentage units form a family of 35 codes. We declare display labels for 87 indicators. Such a declaration gives the label, a short form, whether the label takes an article, the breakdown codes that the label already expresses, and its population phrase. Other indicators use their official name. For a new indicator, a model drafts the declaration from the metadata and a sample of rows, and fixed rules check the draft against this evidence. For example, the label must keep every qualifier of the official name, such as ``(current US\$)'', and every number and breakdown code it expresses must occur in the source. On the 51 indicators whose labels we wrote by hand, the drafted label matches the declared one for 39 and the breakdown codes match for 49. In 3 of the 12 other labels, the draft keeps a qualifier of the official name that our label leaves out, such as ``(constant 2015 US\$)'' for a growth rate that our label calls real. In 8, the draft stays closer to the wording of the official name. In the remaining one, the draft adds ``(modeled estimate)'', which the official name does not contain, and repeats the label of another indicator; the rules flag the added qualifier and the repeated label. They also flag both drafts whose breakdown codes differ from ours. Drafts enter the trusted base only after a reviewer reads them. We drafted the labels of the other 36 declared indicators in this way and reviewed them one by one.

Some metadata that the relations need is absent from the source. Data360 rows do not say whether two indicators are comparable, so the adapter declares four comparability groups (child anthropometry, life expectancy by sex, trade flows as a share of GDP, and sector value added), and \code{cmp} and \code{order} across indicators apply only inside a group. Nor do they record whether a set is complete, which indicator is part of another, or which pairs form a ratio. For this reason, the relations \code{rank}, \code{share} and \code{ratio} are implemented but have no use on live data.

Series keys do not always identify one row: some indicators return a value, a rank and a score under the same key, and such series are left out with a note. Local-currency values share one unit code (XDC) across countries, although the unit is pesos on one row and dong on the next. For such a record, the adapter therefore records the country as a comparability attribute, so no relation compares local-currency values across countries. Observation status is read against the SDMX code list, in which A is a normal value; we assume that Data360 uses the list in this sense, and the provider has not confirmed it. All rows that we retrieved have status A, including series that are modelled estimates, so we exercised the status rules on this source only with modified rows. We record the field LATEST\_DATA but give it no rule.

\subsection{Eurostat}\label{sec:E.2}

For Eurostat, the adapter reads observations through the SDMX 2.1 interface in the SDMX-CSV format, by dataflow and series key. Each row contains the dataflow, the dimensions of the dataflow, the period, the value, a flag string and a confidentiality status.

We take the indicator of a record to be the dataflow together with the codes of its item dimensions, such as the national-accounts item. Sex and age are breakdowns, with ``T'' and ``TOTAL'' as their default codes. The unit dimension gives both the unit and the multiplier. Five unit codes are declared, and a record with any other unit code is not admissible.

We treat the flag string as the status of the record. An empty string is a normal observation. Each of the letters b (break in series), d (definition differs), e and s (estimate), f (forecast), p (provisional) and u (low reliability) has a qualifier word, and the qualifier of a combination such as ``ep'' is the words of its letters. A string that contains b marks a break, while the letters c, n and z block display. A string with any other letter is left undeclared, which makes the record inadmissible. Because the rows give no precision, none is recorded. On this source the precision rule therefore has nothing to compare, and the unit format alone fixes the displayed precision. We declare labels for three indicators and for the 27 member states.

\subsection{Soundness check on Eurostat records}\label{sec:E.3}

In Section~\ref{sec:8.6}, the frames cover a level for every record (with and without the breakdown slot), every change within every series in four realizations and with and without a size, trends and extremes over every window, and every comparison of two countries in one period. Our oracle reads only the raw rows and the rendered sentence, with its own table of country names and flag words, and checks five properties of every accepted rendering: no change spans a row flagged as a break; every flag letter of a cited row has its qualifier word in the sentence; a row for women or men is described as such; every printed figure equals the raw value at the printed precision; and the direction word agrees with the figures printed in the sentence. Of 22,450 frames, 10,147 were accepted, with no violation. When we remove the break rule from the policy, the oracle reports 3,412 violations; with the qualifier words blanked it reports 3,178, and with the sex codes declared as defaults 4,140. It does not read the figures inside labels, such as ``population on 1 January'' and ``(ages 15 to 74)'', as values.

\section{Presentation layer and implementation details}\label{sec:F}

This appendix gives the details of Sections~\ref{sec:6} and \ref{sec:7}.

\subsection{Display reductions}\label{sec:F.1}

We define four reductions that the display layer of Section~\ref{sec:6.1} applies to the verified rendering of a claim.

\begin{itemize}
\item \textbf{Short label.} Once the full label of an indicator has been displayed in an answer, later claims display its declared short label, provided that no other indicator among the records has that name.
\item \textbf{Shared population phrase.} Where several labels share a declared phrase for their population, such as ``among children under 5'', the phrase is displayed with the first label only.
\item \textbf{Possessive ellipsis and pronoun.} Inside a claim that cites one indicator with one breakdown, a label that is repeated after a second possessive is left out (``\ldots{} and Kenya's fell \ldots{}''). A claim that directly follows a claim about the same entity in the same paragraph opens with ``Its''.
\item \textbf{Restated records.} A claim is not displayed when all of its cited records have already been cited by earlier claims of the answer, unless its relation compares two series.
\end{itemize}

After a reduction, the mark covers the displayed form, and the certificate keeps the verified rendering, which a reader can see by inspecting the claim. Two conditions keep the referent of a left-out label or a pronoun unique: either the claim has one indicator and one breakdown, or the directly preceding claim has the same entity. Appendix~\ref{sec:C} reports a defect class in which one of these conditions was too weak (Table~\ref{tab:C2}).

\subsection{Certificates and provisional display}\label{sec:F.2}

Every accepted statement yields a certificate, which is plain data. It contains the source frame and the verified rendering. It lists every record on which the statement rests and every record that its source mentions, each with a digest, its status and its notes; for a window relation, these records include the whole window. It records each relation instance with its arguments and the exact outputs of $f_\rho$. It ends with the version and digest of the policy and the checks that were passed.

Such a certificate can be re-checked from its cited records and the policy alone, and the check fails if a record or the policy has changed since the certificate was issued. Under the cryptographic extension of PCN, a certificate can also be signed and committed, so that a third party can repeat the acceptance decision without trusting the application that displayed the claim.

As an option, the interface can show a provisional rendering of an open span, without a mark. This option is off by default, because a frame that is later rejected would then be visible until it is withdrawn. Early rejection lets the interface show that a claim is being repaired before the model has finished writing it. When a deployment controls decoding, it can also stop and resample at the first failing token.

\subsection{The writing prompt and the inventory of the trusted base}\label{sec:F.3}

\textbf{Prompt generation.} We generate the writing prompt from the policy and the relation library. In the prompt, the text shown beside each slot and each example is produced by the verifier itself, on a small illustrative record set. For this reason, the prompt cannot describe a rendering that the verifier would not write, and it changes whenever the policy changes.

\textbf{Enumeration of the trusted base.} Because assumptions A1 to A5 are claims about a finite vocabulary, that vocabulary should be readable in one place. To this end, the package generates an inventory from the code. This inventory lists the lexicon, the connectors with their conditions, the selectable verbs and comparatives, every relation with its outputs, and the status rules. It also lists the text fragments that the rendering code of each relation can write, which are extracted from the source. We check it with a test that fails when the checked-in inventory differs from the generated one. As a result, a change to any word that a model may type or that the renderer may write appears as a change to one file, which a reviewer can read without reading the code. Two structural limits are enforced where the policy is constructed: a connector can be licensed only under a condition of Table~\ref{tab:5}, and no word can be both a literal and a connector.

\section{Accepted sentences open to question}\label{sec:G}

This appendix describes four kinds of accepted sentence that we found in the experiments and that are true of the records but open to question.

\textbf{Percentages beside rounded levels.} PCC computes a percentage on the exact values and prints it beside rounded levels (Section~\ref{sec:4.7}), so a reader who recomputes it from the printed levels can obtain a slightly different figure. Statistical publications follow this practice and say so in a note. PCC bounds the discrepancy by $\tau$, and the model judges of Section~\ref{sec:8.5} rejected nine faithful sentences for it.

\textbf{Lists in value order.} For \code{order}, the ranked realization is refused unless the listed records are the leading records of their kind in the record set, which is the counterpart, for entities, of the window rule for periods. No such rule applies to the realization that lists the entities in value order without ranks, so it can list four countries while a fifth country in the record set lies between two of them, and a reader may take the list as a ranking.

\textbf{Comparisons by juxtaposition.} ``While'' and ``whereas'' require different subjects over one period, but not that the two statements be comparable, so they can place figures from different sources side by side. In that case no comparative word is written, and the comparison is left to the reader.

\textbf{Levels on either side of a break.} An answer can give two levels on either side of a break in a series as two separate claims. Since each claim is faithful and no word relates them, both are accepted, but a reader may compare them. Our pipeline tells the writer where the breaks lie, and in the run of Section~\ref{sec:8.6} all such answers said so in prose; without that note, three of twelve did not. This prose is not checked. To put the warning under the mark, a renderer rule could attach a note to every level of a series with a break in the record set.

\end{document}